\documentclass{article}
\usepackage[preprint]{neurips_2026}
\usepackage[T1]{fontenc}
\usepackage[protrusion=true,expansion=true]{microtype}
\usepackage[utf8]{inputenc}
\usepackage{amsmath,amssymb,booktabs,tabularx,array,graphicx,xcolor,tikz,placeins,needspace,float}
\usetikzlibrary{arrows.meta}
\usepackage{adjustbox}
\usepackage[hidelinks,bookmarksnumbered]{hyperref}
\hypersetup{pdftitle={Emergent Computational Compatibility between Large Language Models},pdfauthor={Maxwell Fung and Emaan Heidari}}
\definecolor{transferblue}{HTML}{135B83}
\definecolor{controlgray}{HTML}{485565}
\title{Emergent Computational Compatibility\\between Large Language Models}
\author{
Maxwell Fung\textsuperscript{*} \\
University of California, Berkeley \\
\texttt{maxwellfung@berkeley.edu}
\And
Emaan Heidari\textsuperscript{*} \\
University of Southern California \\
\texttt{eheidari@usc.edu}
}
\begin{document}
\frenchspacing
\raggedbottom
\urlstyle{same}
\clubpenalty=5000
\widowpenalty=5000
\displaywidowpenalty=5000
\maketitle
\begingroup\renewcommand{\thefootnote}{\fnsymbol{footnote}}\footnotetext[1]{Equal contribution.}\endgroup

\begin{abstract}

Plato’s Key demonstrates that factual representations can transfer between independently trained large language models (LLMs) through one scaled rotation, and TransLatent shows that grafted models retain predictive capabilities. While these establish representational compatibility, they don't show computational compatibility, because successful predictions alone are blind to each model’s contribution. Even under poor transfer or nearly incompatible preprocessing, simple predictions can succeed if a donor precomputes the answer before handoff or a recipient scavenges clues from the donor embeddings. Proving computational compatibility therefore requires showing that both LLMs contribute significantly, rather than one dominant model masking a weak transfer. We test this by grafting LLMs with a frozen affine transformation on unseen problems neither can solve alone. Across 20 pairings of 5 model families, we taught donors a number code via state matching (0.21\% with output-only training) and recipients invented math operators. Together, they averaged 49.5\% on unseen two-step problems, showing that both contributed distinct, task-essential computations in one forward pass. This result shows that the donor contributed meaningful preprocessing before the handoff, and the recipient interpreted enough of it to continue the problem midway and add its own contribution. Relaxing Plato’s Key’s scaled rotation (12.6\%) to a full affine map fitted by weighted ridge regression (49.5\%) sharply improved accuracy, showing that whole-prompt transfer benefits from greater alignment flexibility. Moreover, explicit state supervision proved unnecessary: training donors purely on prediction error through frozen partners with conflicting operator rules still achieved compatibility. This shows that independently trained LLMs develop compatible computational structures that allow them to combine separately learned capabilities.

\end{abstract}

\section{Introduction}

The Platonic Representation Hypothesis (PRH) posits that independently trained models converge on a shared representation of the world (Huh et al., 2024). Evidence for it is mostly geometric, measuring similarity in how inputs are arranged between two models. Plato’s Key (Cheng et al., 2026) added functional evidence regarding its implication in large language models by showing that transferring the hidden state of one model to another, after one rotation and global scale, can change the output of the recipient. One example of this is taking an embedding representing France from the donor, mapping it with a rotation and one global scale, and putting it in place of Germany in another model’s prompt asking for its capital. Doing so allows the second model to answer Paris (40.3\% median-pair swap success against 56.5\% self-swap). TransLatent (Greenhalgh et al., 2026) extended state transfer to whole sequences and showed that grafted models retain predictive capabilities.

However, representational compatibility and computational compatibility ask distinct questions:

\begin{itemize}\setlength{\itemsep}{1pt}\setlength{\parskip}{1pt}

\item Representational compatibility asks whether two models store static concepts in a linearly alignable coordinate space.

\item Computational compatibility asks whether two models can both contribute significant processing to jointly solve a shared problem.

\end{itemize}

We use the term “internal computation” to describe deriving meaning beyond what is immediately available in the prompt. The MLP layers contribute to retrieving stored knowledge and deriving information beyond that prompt. This likely requires multiple computational steps across layers to derive the added meaning from the core embeddings. Therefore, in order to be compatible, the answering LLM must successfully continue computation initiated by another.

Throughout this work, we operate under the assumption that this is meaningfully distinct from representational compatibility, which simply asks whether one LLM can interpret the hidden states of another. Some may argue that the conceptual overlap is significant, since the goal of each transformer block is to simply increase representational alignment. However, multi-layer backpropagation encourages transformer blocks to specialize and work together as a whole to make predictions. They do not act homogeneously, but must be executed in order, preprocessing embeddings specifically for use in the next transformer block. Therefore, LLMs adopt multi-step strategies to compute predictions, which can differ between two models. Even if their solving strategies differed, their intermediate representations remained sufficiently compatible to combine their computations. In this work, we test whether independently trained LLMs are computationally compatible.

The shortcoming of Plato’s Key and TransLatent in showing computational compatibility is that it is ambiguous how much computation each model contributed towards achieving the correct answer. The first model might already have solved the problem, leaving the second model the much easier task of reading out the answer, instead of the full prompt. This is a failure mode recently reported for cross-model stitching (Thomas, 2026). Alternatively, in whole-sequence grafting, the second model might do most of the work starting from surface linguistic cues, rather than the first model adequately preparing the embeddings up to the midpoint.

In the main tests of Plato’s Key, both models already know the facts in question, so a correct answer does not show which of them supplied it. If the donor supplied the answer beforehand, the recipient did not need to perform any additional computation to retrieve it. It simply needed to read the answer from the donor after it was translated. Since only one model performed the retrieval, we cannot establish that both models contributed task-essential computations toward the solution. To distinguish these explanations, we freeze the interface before teaching either model its task, assign each partner knowledge the other never sees, and vary what one partner learns while holding the other fixed.

TransLatent provides better evidence than Plato’s Key, but leaves the same question open. Their most relevant experiment shows that after grafting two models together, removing either model collapses autoregressive token prediction abilities. However, collapse upon removal only demonstrates that each half is mechanically necessary to make a prediction; it doesn’t quantify the extent of contribution from the donor or recipient. If you randomly delete early or late layers from a single model, performance also collapses, simply because the network is now incomplete. The extent of contribution can vary because both models are already capable of general language modeling. One half could carry the majority of the semantic work while the other only performs token-level routing, surface formatting, or readout. Therefore, retained prediction accuracy alone is not sufficient to conclude computational compatibility between LLMs. There are too many ways the setup could perform a clean representational handoff, simply transferring meaning between two computational frameworks, rather than building a unified one.

\textbf{The graft.} We combine two models which we refer to as the donor and the recipient. Our experiments test 20 donor-recipient pairs from five independently trained model families: Qwen2.5, SmolLM2, TinyLlama, OLMo, and Pythia. The two models are cropped and grafted together at the midpoint. For example, if SmolLM2 was the donor, the grafted model would only use the first 12 of 24 blocks. And if Qwen2.5 was the recipient, we would take its last 14 of 28 blocks to be grafted after SmolLM2. We then apply a linear map frozen before model training. We test maps with different degrees of flexibility: a closed-form orthogonal Procrustes rotation and global scale after centering, norm-weighted rotation, rank-32 corrections, and a full affine ridge regression. Across all cases, the mapping is fitted in closed form on unanswered prompts. Each map is frozen before skill training. We mainly focus on SmolLM2-1.7B grafted with Qwen2.5 across different parameter sizes for scaling checks and deeper mechanism studies.

\FloatBarrier\section{What Would Demonstrate Computational Compatibility?}

Some may argue that our findings also do not demonstrate computational compatibility. While we demonstrated that both models contributed significant processing towards reaching the solution, they may argue that this only demonstrates that that representational compatibility can endure significant prior computation from the donor; without showing that their independently learned capabilities can be combined without explicit intermediate supervision. While this argument could hold merit for the second experiment, where explicit state matching could prepare the intermediate representations for transfer, our third experiment removes this supervision. Even then, training through internal-state matching only pushes alignment towards embeddings from the same transformer block; they are still the intermediate hidden states of the model; it does not explicitly prepare the donor’s intermediate states to be more interpretable by another model.

The third experiment provides further evidence against the counterhypothesis, showing that the donor can achieve transfer with only prediction-error optimization if it is trained on examples more similar to the test-problem format. Because it is optimized for the final output of the entire model, we are transferring hidden-state embeddings in the middle of model computation, not at a clean handoff point. The recipient must continue from the donor mid-computation, showing that both models prepared information for its second half in similar ways.

A subsequent counter-argument is that even with prediction-error backpropagation, freezing the last half of the donor model will still pressure it to form a handoff point at its midpoint, because the rule it learned only exists in its first half. However, we believe that this misses the point. The problem with prior experiments is that they do not show how much each model contributed to the prediction. A weak transfer can be masked by a dominant model. If we show that both models contribute significantly towards solving the problem, it means that the donor contributed meaningful preprocessing before the handoff, and the recipient interpreted enough of it to continue the problem midway and add its own contribution. Even if the second half of the donor was frozen, it still had to preprocess the information specifically for the next frozen layer.

If the recipient model can interpret the donor’s preprocessing then continue the computation from that point using its own post-processing, their computational mechanisms are compatible. However this does not necessarily show similar computational strategies. Even if the result of preprocessing and expected inputs for postprocessing past the midpoint are similar, this outcome could still be achieved with different computational strategies.

\FloatBarrier\section{Overview of Findings}

\textbf{The answerer supplies the fact.} To test against the possibility that the donor (SmolLM2) precomputes the answer before passing it up to the recipient (Qwen2.5), we only teach the recipient the correct answer, while keeping the donor frozen. We teach two copies of the recipient conflicting factual answers. The results show that both Qwen2.5 copies recalled their respective answers on 549 of 1,024 questions from identical SmolLM2 states. Correctness is measured by whether both models return their corresponding correct solutions. The original mismatched map produced zero jointly correct answers (Appendix A). This demonstrates that the recipient retrieved the answer from its weights, not the donor. Whether the donor significantly contributed to prediction remains an open question, investigated by the next experiment.

\textbf{Combining separately learned skills.} We first teach the donor a number code, which simply treats the numbers as keys to retrieve the true values for computation. We then teach the recipient four invented operators, each represented by a sequence of symbols. We randomly assign functions to the symbols to see if the model can recall what each operator does. We test the grafted model on problems requiring both the number code and invented operator to see whether both models can contribute unique skills to the solution. With output-only donor training, the SmolLM2-to-Qwen2.5-1.5B graft solves 0 of 5,520 questions. With state matching, the graft solves 87.5\% with Qwen2.5-1.5B as the recipient, and 99.2\% with Qwen2.5-7B. Restoring the donor’s original weights reduced accuracy to 1.4\%. Restoring the recipient’s instead reduced it to 0.0\%. This demonstrates that both models significantly contributed towards solving the problem. Combining unique skills to solve a harder problem in one forward pass provides strong evidence that the two models are computationally compatible. Their compatibility suggests similar computational strategies.

However, some may argue that our need to explicitly align intermediate representations, instead of using standard prediction error, weakens evidence for computational compatibility. This is because it could better prepare the representations for a clean handoff, which reverts the experiment to simply testing for representation compatibility, instead of computational compatibility. We addressed this concern in our subsequent experiment, which demonstrates that this issue is likely attributed to the model’s inability to generalize to different problem formats, rather than a lack of computational compatibility.

\textbf{Compatibility without explicit state supervision.} A major concern with the prior experiment is that explicit state supervision creates a clear handoff point between the donor and recipient, reducing evidence for claims of computational compatibility. We address this by training a donor on final-answer prediction error alone using three frozen copies of its upper half as teachers. Each upper-half model is trained to use different operators, but none of the three training partners ever assigned a symbol its test-time operation. This way, the donor cannot rely on a single operator, and is encouraged to develop hidden representations of the decoded numbers that multiple downstream models can use.

In this setup, the delegation of tasks is similar to test time: the lower half remembers the number mapping, and the upper half remembers the operator. If the second half of the donor model can be successfully swapped with the second half of the recipient model, it demonstrates that the recipient continue from the donor's  preprocessing, successfully solving the problem and adding its own independently learned capabilities.

We found that with this training method for the donor, the grafted model reached 12.83\% accuracy averaged across 20 model pairings, compared against a baseline accuracy of 1.21\% with an untrained donor. SmolLM2 was an unusually strong donor, averaging 40.14\% accuracy grafted with the four other model families. Without explicit state supervision, every model demonstrated cross-model computational compatibility with another independently trained LLM as the recipient, and the majority of models demonstrated compatibility as the donor. However, two models performed poorly as donors, indicating that computational compatibility is not universal at these model scales. We also found a readout trained on Qwen’s own states could recover over 99\% of decoded digits donated by SmolLM2’s intermediate hidden states. These results demonstrate that computational compatibility can emerge between independently trained LLMs without explicit state supervision.

\textbf{Computational compatibility benefits substantially from the flexibility of a full affine transformation.} Across the 20 model pairings, accuracy increases from 12.6\% using Plato’s Key’s scaled rotation, to 49.5\% with a more flexible full affine transform. The transformation was fitted by weighted ridge regression before skill training. Ridge outperformed scaled rotation in 18/20 pairings and weighted rotation in 20/20, with 8/20 above 50\%, 19/20 above 10\%, and 31.7\% averaged excluding SmolLM2 and Qwen (Section 5.4). Importantly, ridge improves ordinary prompt transfer between frozen models, showing that whole-model grafting benefits from the greater alignment flexibility, rather than just computation intrinsically requiring it. Increasing the flexibility of the transformation further yielded marginal benefit, isolating scaled rotation to affine ridge as an important crossing point. Also, a ridge map fitted solely on unrelated prose carries individual digits (87.0\%) but fails almost completely on operator application (0.08\%) and combined composition (0.09\%; Section 5.5).

\textbf{Reading the donor’s digits in the recipient’s representation space.} We found that if we fitted a readout to Qwen2.5’s digit representations, it could recover all 2,048 decoded lists (8,192 digit positions) from SmolLM2’s mapped states. With output-only training, it recovered the original coded digit at 82.1–83.7\% of positions (Section 5.6). This shows that, with state matching, SmolLM2’s intermediate representations of those digits are similar to Qwen2.5’s.

\textbf{Operator tokenization affects compatibility.} Labeling the operator with \textasciicircum{}\textasciicircum{}\textasciicircum{} instead of \%\%\% increased accuracy on that symbol from 8.9\% to 98.6\% with Qwen2.5 (Section 5.2).

\textbf{Computational compatibility has clear, testable limits.} When the mapping was fitted only on unrelated prose for the 20 model pairings, it transferred individual hidden states for digits at 87\% accuracy, but could barely solve any of the combined skill tasks. However, when we applied the prose-only map to the digit tokens, while using the task-calibrated map everywhere else, accuracy jumped to 96.1\% with Qwen2.5-7B. This suggests that contextual alignment is a major bottleneck. However, when we designed simpler experiments that tested for the same combined skill ability from grafted models, the prose-only map achieved high accuracy. For a code-word experiment where the donor learned a codeword mapped to a word, and the recipient learned a codeword mapped to a rule, the grafted model achieved 68.0\% using a prose-only mapping. And when a similar number-code and operator experiment was conducted, but written in the format of ordinary prose, the prose-only mapping achieved 76.4\% accuracy. This suggests that task-specific mapping calibration is not fundamentally necessary, but prose-only calibration struggles to generalize to some problem formats.

\FloatBarrier\section{Experiment 1: Which Model Supplies the Fact?}

We graft the first half of a frozen donor model to the last half of a trained recipient with a single affine transformation. The two recipients are then trained to predict different answers for a set of invented facts. For example, the frozen donor SmolLM2 reads “Which city serves as the largest city in Norolia?” While one copy of the recipient Qwen2.5 learns the answer is Luanda, the other learns it is Sofia. If both models return their respective cities, the city the grafted model chooses must depend on what Qwen2.5 learned after alignment.

For the experiment, we needed facts that neither model could have possibly seen before in training, so we invented them by mixing names with attributes. We invented 128 countries which each had eight attributes: capital, university town, oldest city, main port, largest city, former capital, railway hub, and financial center. We then assigned a distinct real city to each attribute. There were 16 facts per training group, which paired 2 countries with 8 unique attributes. We only unfroze the ungrafted recipient’s upper half, and trained it with backpropagation to minimize prediction error. Every new batch started from the original recipient weights, and the reader was frozen and blind to anything that occurred during training. All test-time questions in the following table were reworded from their training examples.

\begin{table}[!htb]\centering\caption{Can a grafted model recall facts learned only by the answering model? Exact answers out of 1,024 questions. All questions were reworded. “Recall” measures whether the first copy answered correctly. “Both correct” requires both copies, trained on conflicting facts, to answer the same question correctly according to their respective training.}\par\vspace{3pt}
\small\setlength{\tabcolsep}{5pt}\renewcommand{\arraystretch}{1.07}\begin{tabular*}{\linewidth}{@{\extracolsep{\fill}}lrrrr@{}}\toprule
Map & \shortstack{Qwen2.5\\Recall} & \shortstack{Qwen2.5\\Both correct} & \shortstack{SmolLM2\\Recall} & \shortstack{SmolLM2\\Both correct} \\
\midrule
Scaled rotation & 758 & 549 & 385 & 143 \\
Weighted ridge & 691 & 469 & 360 & 129 \\
Mismatched rotation* & 0 & 0 & 17 & 0 \\
Without grafting & 990 & 966 & 632 & 434 \\
\bottomrule\end{tabular*}\par\smallskip\begin{minipage}{\linewidth}\footnotesize *The original shuffle changed both subject identity and token alignment. Appendix A reports the length-controlled comparison, including the effect of retaining paired prose.\end{minipage}\label{tab:1}\end{table}

We found that, with frozen SmolLM2 as the donor, both copies of Qwen2.5 (the recipient) correctly recalled their respective facts on 549 of 1,024 questions. Without grafting, both copies answered 966 questions correctly. With SmolLM2 as the recipient instead, both copies answered 143 questions correctly, compared with 434 without grafting. The donor could not have supplied the answer to the fact before the handoff, because it never learned either set of facts. The recipient had to identify the requested fact from the transferred prompt and retrieve the answer from its own weights.

\textbf{What happens if we continue to trim down the fact prompt?} In a follow-up on the same questions, Qwen2.5 reached 73.8\% recall accuracy when given the full reworded questions, 65.4\% when the question was shortened (“Norolia, largest city?”), 31.0\% with only the requested attribute (“largest city?”), and with only the country name it reached 7.5\% accuracy (“Norolia?”). When information was removed, the accuracy declined closely to expectations. The attribute alone gave about half the accuracy of the full question, consistent with guessing between two countries. The country alone left eight possible attributes.

These results demonstrate that through a single affine map, a recipient model can interpret a full prompt embedding transferred from an independently trained donor model. This provides strong evidence that whole phrases, not only single-word concepts, can be transferred between independently trained LLMs. This is an important preliminary finding to lay the groundwork for subsequent experiments.

\FloatBarrier\section{Experiment 2: Can Two Models Combine Separately Learned Skills?}

At test time, the prompt provides two integers and asks the grafted model to perform two skills to compute an answer. The donor and recipient both learn separate skills and are expected to combine them at test time to solve the problem. The two skills are:

\begin{enumerate}\setlength{\itemsep}{1pt}\setlength{\parskip}{1pt}

\item \textbf{Decode the numbers.} SmolLM2 (the donor) learns a color-keyed digit substitution from examples. Under Red, 13 means 83 and 78 means 52. Tested alone, the reader prints 8352.

\item \textbf{Apply the operation.} Qwen2.5 (the recipient) learns from 4,096 plain-number examples that \#\#\# means addition in this assignment, and must therefore output 135.

\end{enumerate}

In the combined test (Figure 1), the first \texttt{Answer:} field stays empty. Only the donor’s midpoint hidden states cross the frozen handoff. The graft generates its answer after the second \texttt{Answer:} field.

\begin{figure}[!htbp]
\centering
\resizebox{\linewidth}{!}{%
\begin{tikzpicture}[font=\small,>=Stealth,
stage/.style={draw=transferblue!75,fill=transferblue!5,rounded corners=2pt,align=center,minimum height=10mm,inner sep=4pt},
edge/.style={->,semithick,draw=controlgray}]
\node[anchor=west] at (0,0) {\textbf{A\quad Can the reader decode the list on its own?}};
\node[align=left,anchor=west] (a) at (0,-.88) {\texttt{Red: List 13 and 78.}\\\texttt{Answer:}};
\node[stage,text width=4.4cm] (b) at (7.05,-.88) {SmolLM2\\all layers};
\node[align=left] (c) at (12.02,-.88) {\textbf{8352}\\both readers correct};
\draw[edge](a)--(b);\draw[edge](b)--(c);
\draw[controlgray!35] (0,-1.75)--(13.85,-1.75);
\node[anchor=west] at (0,-2.18) {\textbf{B\quad Can Qwen use the reader's work without seeing its answer?}};
\node[align=left,anchor=west] (d) at (0,-3.35) {\texttt{Red: List 13 and 78.}\\\texttt{Answer:}\\\textcolor{transferblue}{\texttt{Apply \#\#\#.}}\\\textcolor{transferblue}{\texttt{Answer:}}};
\node[stage,text width=1.82cm] (e) at (5.35,-3.35) {SmolLM2\\first half};
\node[stage,text width=1.45cm,fill=black!3,draw=controlgray] (f) at (7.82,-3.35) {Frozen\\map};
\node[stage,text width=1.85cm] (g) at (10.28,-3.35) {Qwen2.5\\second half};
\node[align=center] (h) at (12.98,-3.35) {\textbf{135}\\with state\\matching};
\draw[edge](d)--(e);\draw[edge](e)--(f);\draw[edge](f)--(g);\draw[edge](g)--(h);
\end{tikzpicture}
}
\caption{A held-out example. Both copies of SmolLM2 printed 8352 and stopped. We then repeated the same prefix and appended the operator instruction. Only the copy trained with state matching enabled Qwen2.5 to return 83 + 52 = 135 exactly, with the rotation and with the ridge map. Neither graft received the string 8352.}
\end{figure}
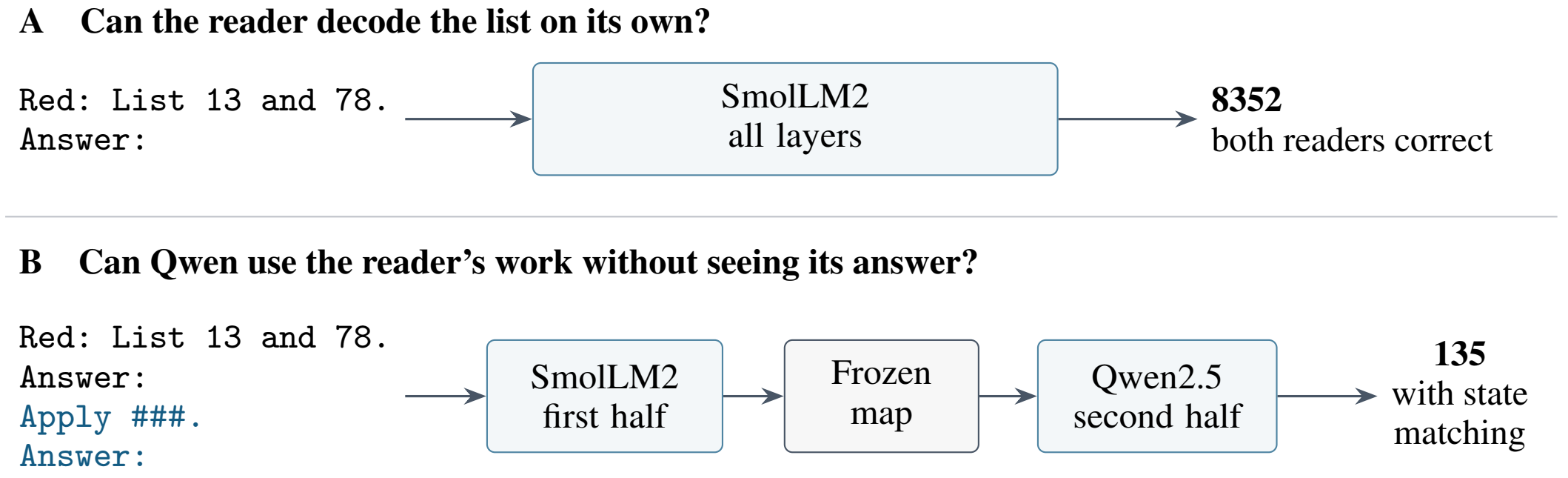

\textbf{Connect first.} Before assigning meanings to the codes and symbols, we run both pretrained models on 1,024 strings containing the question frames, number pairs, and random four-digit continuations. Because the two models split text into different tokens, we pair their states wherever both end a token at the same character and fit a single affine transformation in closed form between their midpoints on those pairs—comparing closed-form orthogonal Procrustes rotation (Schönemann, 1966) with one global scale, norm-weighted rotation, rank-32 corrections, and full affine ridge regression (Hoerl \& Kennard, 1970) (Appendix A).

\textbf{Teach each model its own step.} We update the donor’s first three blocks to print the decoded list. The recipient receives ordinary numbers defining four symbols by example: addition, absolute difference, reverse concatenation (83 and 52 give 5283), and digit interleaving (8532), prefixed by a random color word that reveals nothing about the code (Section 5.3 tests removing it). We update only the recipient’s two blocks immediately above the midpoint. Neither model ever sees the other’s skill.

\textbf{Change how the reader learns.} One reader trains only on printing the decoded digits (output training). A second starts from the same checkpoint, sees the same minibatches in the same order, and adds state matching: for a coded list that means 83 and 52, we run the frozen original reader on the plain list 83 and 52 and minimize normalized MSE against its midpoint states ($\lambda=10$, with $5\times$ weight on positions where tokens change; Appendix C.1). Neither the recipient nor the map participates in reader training.

\subsection{How does the donor’s training affect the graft?}

Across three assignments, the output-trained SmolLM2 reader prints 661 of 768 lists correctly and the state-matched reader prints 764. To avoid rewarding state matching simply for decoding more examples, we isolate the 658 lists on which both readers print the exact same correct digits and stop (2,632 operator questions).

\begin{table}[!htb]\centering\caption{Exact answers on 2,632 operator questions from lists both readers decoded correctly. Within each row only the reader changes.}\par\vspace{3pt}
\small\setlength{\tabcolsep}{5pt}\renewcommand{\arraystretch}{1.07}\begin{tabular*}{\linewidth}{@{\extracolsep{\fill}}llrr@{}}\toprule
Answerer & Frozen map & \shortstack{Output\\training} & \shortstack{Add state\\matching} \\
\midrule
Qwen2.5-1.5B & Scaled rotation & 0 (0.0\%) & 1,902 (72.3\%) \\
Qwen3-1.7B & Scaled rotation & 7 (0.3\%) & 1,572 (59.7\%) \\
Qwen2.5-1.5B & Weighted ridge & 3 (0.1\%) & 1,705 (64.8\%) \\
Qwen3-1.7B & Weighted ridge & 13 (0.5\%) & 1,804 (68.5\%) \\
\bottomrule\end{tabular*}\label{tab:2}\end{table}

Output training alone yielded at most 13 correct answers in any condition, whereas state matching enabled a majority across all four cells (74.7\%, 70.8\%, and 72.0\% across assignments for Qwen2.5 + rotation; over all 3,072 questions, gains of +72.6 pts [72.0, 73.3] for Qwen2.5 and +60.7 pts [59.6, 61.9] for Qwen3). Across the broader 5-family suite (Section 5.4), restricting evaluation to examples where both donors independently printed the correct decoded digits shows the same sharp gap: 0.15\% grafted accuracy for output-only versus 47.30\% for hidden-state matching. The reader’s ability to print the correct intermediate value therefore leaves open whether another model can continue from its midpoint.

\subsection{How do operator token boundaries affect accuracy?}

The remaining errors follow a single symbol, not an operation. With \&\&\&, \#\#\#, and @@@, the Qwen2.5 graft solved 94.1–97.3\% of questions, but with \%\%\% it solved only 6 of 658 (0.9\%)—even though intact Qwen2.5 solved 99.1\% of plain \%\%\% questions. In “Apply \%\%\%.”, SmolLM2 merges the last percent sign and period (\%\% \%.), while Qwen does not (\% \%\%), leaving no shared token-end boundary inside the symbol during calibration. In “Evaluate 13 \%\%\% 78.”, where both models split \%\%\% alike, the Qwen2.5 graft solved 95.6\%.

\begin{table}[!htb]\centering\caption{Tokenization of each operator symbol in "Apply \%\%\%." (without leading spaces) and exact accuracy (\%) on 658 questions per symbol.}\par\vspace{3pt}
\small\setlength{\tabcolsep}{3pt}\renewcommand{\arraystretch}{1.07}\begin{adjustbox}{max width=\linewidth}\begin{tabular}{@{}lrrrrrrr@{}}\toprule
Symbol & \shortstack{SmolLM2\\tokens} & \shortstack{Qwen\\tokens} & Shared end & \shortstack{Qwen2.5\\graft} & \shortstack{Qwen3\\graft} & \shortstack{Qwen2.5\\alone} & \shortstack{Other\\prompt} \\
\midrule
\&\&\& & \&\&\& & \&\& \& & yes & 94.1\% & 99.1\% & 93.9\% & 94.8\% \\
\#\#\# & \#\#\# & \#\#\# & yes & 97.3\% & 45.9\% & 99.8\% & 73.8\% \\
@@@ & @ @@ & @ @@ & yes & 96.8\% & 87.2\% & 98.0\% & 96.1\% \\
\%\%\% & \%\% \%. & \% \%\% & no & 0.9\% & 6.7\% & 99.1\% & 95.6\% \\
\bottomrule\end{tabular}\end{adjustbox}\label{tab:3}\end{table}

To test this explanation, we replaced \%\%\% with \textasciicircum{}\textasciicircum{}\textasciicircum{} (split identically by both models) while keeping all codes, numbers, meanings, and minibatches fixed. On the same three assignments, the third symbol rose from 0.8\% to 95.6\% with Qwen2.5 and overall accuracy from 72.2\% to 92.1\%. Across eight new balanced assignments, the third symbol rose from 8.9\% to 98.6\% and overall accuracy from 64.9\% to 87.5\% (+22.7 pts, 95\% CI [7.9, 37.5]). With \%\%\%, 1,187 of 1,940 wrong answers were the exact result of a different operation on the right decoded numbers—the numbers crossed the handoff, but the answerer misread the symbol. With Qwen3 + rotation, the third symbol rose (34.9\% $\to$ 66.7\%), though overall accuracy did not (62.0\% $\to$ 61.8\%; Appendix B).

\subsection{New assignments, model sizes and component ablations}

On the eight new assignments with \textasciicircum{}\textasciicircum{}\textasciicircum{} and 1,380 identically decoded lists (5,520 questions), we add Qwen2.5 at 0.5B, 3B, and 7B parameters.

\begin{table}[!htb]\centering\caption{Five Qwen answerers on eight new assignments (exact accuracy \%, 5,520 questions). Weighted rotation applies the inverse-squared target-norm weights of the ridge map.}\par\vspace{3pt}
\small\setlength{\tabcolsep}{3pt}\renewcommand{\arraystretch}{1.07}\begin{adjustbox}{max width=\linewidth}\begin{tabular}{@{}lrrrrrr@{}}\toprule
Answerer & Width & Rotation & \shortstack{Weighted\\rotation} & Ridge & \shortstack{Output training\\(best)} & \shortstack{Mismatched\\map} \\
\midrule
Qwen2.5-0.5B & 896 & 69.5\% & 85.2\% & 92.0\% & 0.3\% & 0.0\% \\
Qwen2.5-1.5B & 1,536 & 87.5\% & 84.9\% & 88.5\% & 0.2\% & 0.0\% \\
Qwen2.5-3B & 2,048 & 1.5\% & 73.6\% & 90.7\% & 0.4\% & 0.0\% \\
Qwen2.5-7B & 3,584 & 99.2\% & 98.4\% & 99.4\% & 0.0\% & 0.0\% \\
Qwen3-1.7B & 2,048 & 61.8\% & 86.4\% & 96.0\% & 0.6\% & 0.0\% \\
\bottomrule\end{tabular}\end{adjustbox}\label{tab:4}\end{table}

\textbf{When the rotation fails.} Unweighted rotation collapsed on Qwen2.5-3B (1.5\%, and 2.9\% even on plain lists). Diagnostics revealed that the first prompt token (Red/Blue) has a hidden-state norm 56–231$\times$ larger than all other tokens, accounting for 95–96\% of centered squared variance and shrinking other states to 0.36$\times$ their proper scale on 3B (Appendix B). Weighting by inverse squared target norm fixed this: 73.6\% on 3B, 86.4\% on Qwen3, and >= 84.9\% on all other answerers.

\textbf{Does the graft need both models?} Table~\ref{tab:5} ablates each component. Trained Qwen alone solves 1.4\% (coincidental collisions where printed and decoded numbers yield the same result); SmolLM2 alone solves 0.0\%. Original SmolLM2 + trained Qwen applies the right operator to the wrong/printed numbers (99.2\% on Qwen2.5-7B), and mismatched maps solve 0.0\%.

\begin{table}[!htb]\centering\caption{Single-component and interface ablations (rotation map, 5,520 questions).}\par\vspace{3pt}
\small\setlength{\tabcolsep}{5pt}\renewcommand{\arraystretch}{1.07}\begin{adjustbox}{max width=\linewidth}\begin{tabular}{@{}lrrrr@{}}\toprule
System & List & Qwen2.5-1.5B & Qwen2.5-7B & Qwen3-1.7B \\
\midrule
State-matched SmolLM2 alone & coded & 0.0\% & 0.0\% & 0.0\% \\
Trained Qwen alone & coded & 1.4\% & 1.4\% & 1.4\% \\
Graft: original SmolLM2, trained Qwen & coded & 1.4\% & 1.4\% & 1.3\% \\
Graft: state-matched SmolLM2, original Qwen & coded & 0.0\% & 0.0\% & 0.0\% \\
Graft: both trained, mismatched map & coded & 0.0\% & 0.0\% & 0.0\% \\
Graft: both trained & coded & 87.5\% & 99.2\% & 61.8\% \\
Graft: original SmolLM2, trained Qwen & plain & 94.1\% & 99.2\% & 77.1\% \\
Trained Qwen alone & plain & 97.7\% & 99.5\% & 99.5\% \\
\bottomrule\end{tabular}\end{adjustbox}\label{tab:5}\end{table}

\textbf{Does the answerer need the color word?} Replacing Red/Blue with the neutral word Data in Qwen’s training kept 86.7\% (1.5B) and 91.9\% (7B); replacing it in reader state targets too kept 85.4\% and 88.9\% (output training $\leq$ 7 answers; Appendix D.2).

\subsection{How much alignment flexibility do the five model families need?}

To test whether computational compatibility extends beyond SmolLM2 and Qwen, we evaluated five independently pretrained model families across all 20 directed pairings (SmolLM2, Qwen2.5, TinyLlama, OLMo, and Pythia). Table~\ref{tab:6} reports the top 10 ridge pairings alongside the full 20-pairing average.

\begin{table}[!htb]\centering\caption{Combined number-code and operator accuracy across 5 model families and 20 directed pairings (top 10 ridge pairings shown).}\par\vspace{3pt}
\small\setlength{\tabcolsep}{5pt}\renewcommand{\arraystretch}{1.07}\begin{tabular*}{\linewidth}{@{\extracolsep{\fill}}lrr@{}}\toprule
Donor $\to$ Recipient & Scaled Rotation & Full Affine Ridge \\
\midrule
SmolLM2 $\to$ Qwen2.5 & 96.39\% & 97.69\% \\
SmolLM2 $\to$ TinyLlama & 0.29\% & 93.68\% \\
TinyLlama $\to$ SmolLM2 & 0.00\% & 79.36\% \\
TinyLlama $\to$ Qwen2.5 & 0.00\% & 76.69\% \\
Qwen2.5 $\to$ TinyLlama & 0.00\% & 69.99\% \\
SmolLM2 $\to$ OLMo & 0.00\% & 60.19\% \\
Qwen2.5 $\to$ SmolLM2 & 43.49\% & 56.28\% \\
Pythia $\to$ TinyLlama & 64.03\% & 52.15\% \\
SmolLM2 $\to$ Pythia & 0.03\% & 49.51\% \\
TinyLlama $\to$ Pythia & 13.80\% & 48.76\% \\
Average (all 20) & 12.62\% & 49.47\% \\
\bottomrule\end{tabular*}\label{tab:6}\end{table}

Relaxing the interface from scaled rotation to full affine ridge dramatically expands compatibility across families: 18/20 pairings improved over ordinary rotation, 20/20 improved over weighted rotation, 19/20 exceeded 10\% accuracy, and 8/20 exceeded 50\%. Even excluding both original families (SmolLM2 and Qwen), average accuracy reached 31.7\%.

To isolate the role of alignment flexibility, we systematically relaxed the transformation connecting donor and recipient—keeping every map a single weight matrix and bias, fitted in closed form, frozen before skill training, and free of nonlinearities (Table~\ref{tab:7}).

\begin{table}[!htb]\centering\caption{Transformation flexibility sweep averaged across model pairings.}\par\vspace{3pt}
\small\setlength{\tabcolsep}{5pt}\renewcommand{\arraystretch}{1.07}\begin{tabular*}{\linewidth}{@{\extracolsep{\fill}}lrrrr@{}}\toprule
Experiment & Rotation & \shortstack{Weighted\\rot.} & \shortstack{Rank-32\\corr.} & \shortstack{Full affine\\ridge} \\
\midrule
Individual digit recognition & 91.6\% & 81.0\% & 97.7\% & 99.8\% \\
Single-digit replacement & 47.9\% & 40.6\% & 61.8\% & 64.3\% \\
Factual recall & 14.9\% & 14.7\% & 22.1\% & 25.6\% \\
Conflicting factual recall & 6.7\% & 6.4\% & 9.2\% & 11.4\% \\
Operator application (plain) & 15.8\% & 28.4\% & 52.2\% & 71.8\% \\
Combined capabilities & 12.6\% & 20.2\% & 34.7\% & 49.5\% \\
\bottomrule\end{tabular*}\label{tab:7}\end{table}

A scaled rotation frequently suffices for transferring individual representations (91.6\%), whereas combining independently learned computations gains substantially at each step of added flexibility (12.6\% $\to$ 20.2\% $\to$ 34.7\% $\to$ 49.5\%). Important qualification: these experiments do not establish that computation intrinsically requires greater transformation flexibility than static representation, because ridge also substantially improved ordinary prompt transfer when no donor computation was required (e.g., plain operator application rose from 15.8\% to 71.8\%). The defensible claim is that composing independently learned computations through whole-model grafting benefits substantially from greater alignment flexibility than the restricted scaled rotation emphasized in Plato’s Key.

\subsection{What transfers through a map fitted only on unrelated prose?}

We next tested whether a single affine ridge transformation fitted exclusively on unrelated prose can carry both individual representations and whole-sequence computations (Table~\ref{tab:8}).

\begin{table}[!htb]\centering\caption{Task-calibrated ridge vs. unrelated-prose ridge across five tasks (evaluation subsets in Appendix B.2).}\par\vspace{3pt}
\small\setlength{\tabcolsep}{5pt}\renewcommand{\arraystretch}{1.07}\begin{tabular*}{\linewidth}{@{\extracolsep{\fill}}lrr@{}}\toprule
Experiment & Task-calibrated ridge & Unrelated-prose ridge \\
\midrule
Individual digit recognition & 99.8\% & 87.0\% \\
Single-digit replacement & 65.1\% & 51.3\% \\
Factual recall & 23.1\% & 13.0\% \\
Operator application & 74.8\% & 0.08\% \\
Combined capabilities & 49.3\% & 0.09\% \\
\bottomrule\end{tabular*}\label{tab:8}\end{table}

A model can successfully interpret another model’s individual digit representations through a prose-only map (87.0\%) while being almost completely unable to continue computation from its entire transferred sequence (0.08–0.09\%). This directly supports the distinction between representational and computational compatibility.

\subsection{Can a recipient’s digit classifier read the donor’s decoded numbers?}

A linear readout trained with the code recovered 2,042/2,048 lists from output-trained SmolLM2 and 2,048/2,048 from state-matched—but also 1,307 from the original reader, showing it performed decoding itself. We therefore fitted a second readout only on Qwen’s own plain-list states and applied it to SmolLM2’s mapped states (8,192 positions; chance decoded accuracy from printed digits is 11.1\%).

\begin{table}[!htb]\centering\caption{Qwen’s native digit readout applied to SmolLM2’s mapped states (8,192 positions).}\par\vspace{3pt}
\small\setlength{\tabcolsep}{3pt}\renewcommand{\arraystretch}{1.07}\begin{tabular*}{\linewidth}{@{\extracolsep{\fill}}lrrrrrrr@{}}\toprule
Map & Answerer & Orig. Pr. & Orig. Dec. & Out. Pr. & Out. Dec. & State Pr. & State Dec. \\
\midrule
Rotation & Qwen2.5-1.5B & 100.0\% & 11.1\% & 82.9\% & 16.7\% & 11.1\% & 100.0\% \\
Rotation & Qwen2.5-7B & 100.0\% & 11.1\% & 83.7\% & 18.7\% & 11.1\% & 100.0\% \\
Rotation & Qwen3-1.7B & 100.0\% & 11.1\% & 82.1\% & 18.0\% & 11.1\% & 100.0\% \\
Prose rotation & Qwen2.5-1.5B & 84.6\% & 10.6\% & 64.1\% & 17.2\% & 11.3\% & 86.2\% \\
Prose rotation & Qwen2.5-7B & 98.5\% & 11.1\% & 76.3\% & 17.6\% & 11.4\% & 97.6\% \\
Prose rotation & Qwen3-1.7B & 85.9\% & 9.9\% & 55.4\% & 14.7\% & 10.8\% & 85.3\% \\
Mismatched prose & Qwen2.5-1.5B & 12.8\% & 10.1\% & 13.5\% & 11.7\% & 9.4\% & 13.2\% \\
Mismatched prose & Qwen2.5-7B & 11.1\% & 11.4\% & 11.3\% & 11.1\% & 10.7\% & 10.7\% \\
Mismatched prose & Qwen3-1.7B & 8.8\% & 10.5\% & 10.6\% & 9.8\% & 10.4\% & 8.4\% \\
\bottomrule\end{tabular*}\label{tab:9}\end{table}

With state matching, Qwen’s native readout reads the decoded digits at 100.0\% through the task rotation—and 85.3–97.6\% even through a rotation fitted solely on 5,512 lines of unrelated prose. After output-only training, the same readout still sees the coded digits at 82.1–83.7\% of positions, explaining why the partner cannot act on them.

\FloatBarrier\section{Experiment 3: Is Explicit State Supervision Necessary?}

A natural objection to Experiment 2 is that state matching explicitly steers the donor’s midpoint toward its own pretrained plain-number states—leaving open whether computational compatibility can emerge from task supervision alone. Here we remove all explicit intermediate supervision: the donor receives no hidden-state targets, no intermediate digit labels, and no feedback from the recipient or alignment map. Instead, we train only the donor’s first three blocks purely on final-answer loss through multiple frozen copies of its own upper half, each independently taught conflicting meanings for the operator symbols (e.g., Teacher 1 maps \#\#\# to subtraction, Teacher 2 to reverse concatenation, Teacher 3 to interleaving, while the unseen recipient maps \#\#\# to addition). A random teacher is selected at each step, creating pressure to emit a partner-agnostic intermediate representation.

\subsection{Training through multiple frozen partners}

Across the 20-direction ridge evaluation, donor training method sharply governs transferability (Table~\ref{tab:10}).

\begin{table}[!htb]\centering\caption{Combined accuracy across 20 directions using affine ridge by donor training method.}\par\vspace{3pt}
\small\setlength{\tabcolsep}{5pt}\renewcommand{\arraystretch}{1.07}\begin{tabular*}{\linewidth}{@{\extracolsep{\fill}}lr@{}}\toprule
Donor training method & Combined accuracy (ridge) \\
\midrule
Untrained donor & 1.21\% \\
Output-only training & 0.21\% \\
Training through 1 partner & 2.14\% \\
Training through 3 partners & 12.83\% \\
Explicit hidden-state match & 49.47\% \\
\bottomrule\end{tabular*}\label{tab:10}\end{table}

On three fresh SmolLM2-to-Qwen assignments (3,072 questions per recipient), training through a single frozen partner yields near-zero transfer, while three conflicting frozen partners unlock substantial zero-shot computational compatibility across every recipient and all nine model-assignment combinations (Table~\ref{tab:11}).

\begin{table}[!htb]\centering\caption{Zero-shot transfer without explicit state supervision (3 fresh assignments, 3,072 questions per recipient).}\par\vspace{3pt}
\small\setlength{\tabcolsep}{5pt}\renewcommand{\arraystretch}{1.07}\begin{adjustbox}{max width=\linewidth}\begin{tabular}{@{}lrrrr@{}}\toprule
Recipient & \shortstack{1 frozen\\partner} & \shortstack{3 frozen\\partners} & \shortstack{3 partners (4\\digit states only)} & \shortstack{All except\\digits} \\
\midrule
Qwen2.5-1.5B & 0.00\% & 42.77\% & 76.82\% & $\leq$1.30\% \\
Qwen3-1.7B & 6.61\% & 54.46\% & 61.85\% & $\leq$1.30\% \\
Qwen2.5-0.5B & 1.01\% & 24.74\% & 39.19\% & $\leq$1.30\% \\
\bottomrule\end{tabular}\end{adjustbox}\par\smallskip\begin{minipage}{\linewidth}\footnotesize Table~\ref{tab:11} uses a scaled rotation. Table~\ref{tab:10} uses weighted ridge and averages all 20 directions. Appendix L gives the paired controls.\end{minipage}\label{tab:11}\end{table}

Critically, a digit classifier trained exclusively on Qwen’s plain-number representations recovered over 99\% of the decoded digits from each three-partner reader, averaged across fresh assignments. Nobody supervised the donor’s midpoint states toward those representations; diverse downstream pressure caused them to emerge spontaneously in a subspace readable by an independently pretrained model family.

\subsection{Held-out operations and automatic selection of donor states}

In Section 6.1, SmolLM2 never saw Qwen’s symbol-to-operation assignments, but it still trained through all four underlying operations across its three teachers. To eliminate even that overlap, we withheld an entire mathematical operation from the donor’s training. Across the 20-direction evaluation (one assignment; requires an additional reader pass), selective digit-state transfer improved performance in 19 of 20 directions: untrained donor 1.34\%, entire trained donor sequence 5.42\%, only trained digit states 24.05\%, and everything except trained digit states 0.65\%.

Across 24 SmolLM2-to-Qwen holdout runs (four held-out operations $\times$ three code assignments $\times$ two Qwen recipients; 768 questions per operation), full grafting still succeeded on several unseen operations—especially with Qwen3 (46.6\% addition, 48.3\% absolute difference, 27.2\% overall vs. 1.3\% untrained baseline; Qwen2.5: 15.5\% reverse concatenation, 4.4\% overall vs. 1.2\% baseline). Transferring only the four trained digit states jumped overall accuracy to 51.5\% on Qwen2.5 and 47.0\% on Qwen3 (vs. 0.0\% and 0.9\% for everything except digits). On Qwen2.5 held-out interleaving, decoded digits were 100.0\% recoverable, the full prompt scored 2.2\%, and transferring only the four digit states jumped to 85.4\%.

\textbf{Automatic representation selection.} To recover this gain without manually specifying digit positions, we run both the original and trained readers, estimate which token each midpoint state represents using unlabeled calibration examples, and selectively take the trained reader’s state wherever the represented token changed (retaining the original reader’s state elsewhere). On two fresh held-out-operation assignments with Qwen2.5-1.5B (2,048 questions), this simple token-identity rule closed most of the gap to the manual digit-position oracle (Table~\ref{tab:12}).

\begin{table}[!htb]\centering\caption{Separating transferable representations from interference (Qwen2.5-1.5B, 2 fresh assignments, 2,048 held-out-operation questions).}\par\vspace{3pt}
\small\setlength{\tabcolsep}{5pt}\renewcommand{\arraystretch}{1.07}\begin{tabular*}{\linewidth}{@{\extracolsep{\fill}}lr@{}}\toprule
Selection method & Accuracy \\
\midrule
Random four positions & 1.32\% \\
Highest prediction confidence & 1.37\% \\
Largest activation changes & 10.55\% \\
Agreement between readers & 20.46\% \\
Entire trained prompt & 25.34\% \\
Automatic activation-change threshold & 37.30\% \\
Automatic token-identity change & 38.43\% \\
Manually specified digit positions & 42.58\% \\
\bottomrule\end{tabular*}\label{tab:12}\end{table}

\textbf{Controls: partner diversity and prose regularization.} Across 1, 2, 3, 4, 8, and 16 frozen training partners at fixed reader budget (600 updates, Qwen2.5-1.5B, 2,048 held-out-operation questions), transfer improved sharply from 1 partner (2.39\%) to 2 (12.16\%) and 3 (25.34\%), then plateaued/fluctuated with no consistent scaling law beyond three partners (4: 25.15\%, 8: 10.99\%, 16: 23.19\%). Regularizing SmolLM2 toward its pretrained activations on unrelated prose was counterproductive at both tested strengths (25.34\% $\to$ 11.47\% moderate, 6.69\% strong). Thus, diverse downstream pressure—not weight/activation anchoring—drives emergent compatibility.

\FloatBarrier\section{What Do the Experiments Establish About Computational Compatibility?}

Together, all three experiments rule out single-model explanations, establish generality across five model families, and eliminate explicit state matching as a requirement. In Experiment 1, changing the facts taught to Qwen2.5 changed which city it retrieved from identical reader states. In Experiment 2, changing how the donor learned the code changed whether the recipient could operate on the decoded numbers under strict skill separation, generalizing across 20 directed pairings (49.5\% with affine ridge vs. 12.6\% with scaled rotation). In Experiment 3, diverse downstream pressure spontaneously produced the same readable intermediate digits ($>$99\% native readout) and enabled zero-shot composition even on held-out operations, without any intermediate state supervision.

\textbf{Evidence for computational compatibility.} Four observations fit a shared representation that supports joint computation:

\begin{enumerate}\setlength{\itemsep}{1pt}\setlength{\parskip}{1pt}

\item \textbf{Closed-form affine interfaces suffice across five families:} weighted orthogonal rotation worked across all five Qwen answerers (73.6–98.4\%), and relaxing to a full affine ridge map expanded average 20-pairing accuracy across five model families from 12.6\% to 49.5\% (19/20 $>$ 10\%, 8/20 $>$ 50\%).

\item \textbf{Native readout alignment:} the answerer’s own digit readout decodes the reader’s intermediate states at 100.0\% with state matching (Table~\ref{tab:9}) and $>$99\% with multi-partner task supervision alone (Section 6.1).

\item \textbf{Mismatched calibration:} mismatched maps gave 0.0\% on the eight new assignments of Experiment 2 and eliminated jointly correct answers in the original Experiment 1 control (see Appendix A for the padding confound and the length-controlled audit).

\item \textbf{Part of the match is task-agnostic:} sending only the four digits through the prose rotation and the rest through the task rotation kept 72.1\% (Qwen2.5-1.5B) and 96.1\% (Qwen2.5-7B), vs. 0.6–0.7\% with mismatched prose (Appendix B). On four new skill families (Appendix F), a prose-only rotation let Qwen3 solve 68.0\% of word-rule questions and 76.4\% of sentence-completion arithmetic questions (0/2,688 mismatched).

\end{enumerate}

\textbf{Limits of this evidence.} High accuracy on the List prompt required a map calibrated on the task format. Under affine ridge, a prose-only map still recognized digits at 87.0\% yet collapsed on operator application (0.08\%) and combined composition (0.09\%; Table~\ref{tab:8}). Moreover, affine ridge improved ordinary prompt transfer when no donor computation was required, so we cannot claim that computation intrinsically demands more flexibility than representation—only that whole-sequence grafting benefits substantially from it. On extended generation and multi-step arithmetic across families, compatibility also drops sharply:

\begin{table}[!htb]\centering\caption{Extended generation and sequential arithmetic limitations across model families.}\par\vspace{3pt}
\small\setlength{\tabcolsep}{5pt}\renewcommand{\arraystretch}{1.07}\begin{tabular*}{\linewidth}{@{\extracolsep{\fill}}lrr@{}}\toprule
Experiment & Scaled Rotation & Full Affine Ridge \\
\midrule
Teacher-forced passage accuracy & 33.6\% & 55.1\% \\
Exact passage recall & 2.6\% & 2.7\% \\
Sequential arithmetic (intermediate result supplied) & 12.1\% & 46.6\% \\
Sequential arithmetic (both ops performed internally) & 0.2\% & 1.5\% \\
\bottomrule\end{tabular*}\label{tab:13}\end{table}

Removing the color word reduced Qwen2.5-7B accuracy from 99.2\% to 91.9\% (Appendix D.2). Accuracy did not rise monotonically with scale, reversed roles (Qwen $\to$ SmolLM2) topped out at 50.9\% on the List prompt (85.6\% on Evaluate + ridge; Appendix B, C.4), and our models share likely overlapping web pretraining data. In Experiment 3, the initial 20-direction selective-transfer test covers one assignment (see Appendix L for replications) and needs an additional reader pass, automatic token-identity selection was evaluated on Qwen2.5-1.5B and two fresh assignments, and partner-count gains varied across code assignments. Finally, stitched networks can cooperate while representing different information (Smith et al., 2025); our results provide functional evidence for aligned computational interfaces in the tested pairs, not proof of identical algorithms.

New skills do not join the shared representation by themselves under single-task output training. Output-trained donors printed the exact right digits yet failed completely at the handoff (0.15–0.21\% across 20 pairings), because Qwen’s native readout still saw mostly coded digits (Table~\ref{tab:9}). Either explicit self-referenced state matching (Experiment 2) or diverse multi-partner pressure (Experiment 3) steers the reader into the pretrained representational form the frozen map can translate. Controls in Appendix D.1 confirm that extended output training, a private digit head, and shuffled state matching all leave graft accuracy at 0.0–1.6\% even when linear readouts hit 97.4–100.0\%. Moreover, Appendix H shows that supervising downstream positions matters: matching only the four operand digits yields just 1.2\% on Qwen2.5, while matching the full sequence on only 10\% of training lists achieves 67.5\%.

How far does this division of labor extend? Causal activation patching (Appendix C.4) shows the answerer truly uses the transferred operand states: keeping all except digits collapses accuracy to 0.8–1.1\%, while patching just the first digit from an alternate-color run produces the exact predicted counterfactual answer on 54.8\% (1,677/3,060) of trials. Three readers crossed with three answerers using one fixed rotation all succeeded (58.1–85.4\%, vs. 0/9,216 output-only; Appendix E). On harder tasks, clear boundaries appear: a two-hop graph task worked 1,536/1,536 via text but only 204/1,536 (13.3\%, near 12.5\% chance) via latent handoff (Appendix J); combining field states from two separate alias readers scored 0/137 (Qwen2.5) and 1/137 (Qwen3) vs. 137/137 via text (Appendix K); and on a record-reversal task, a causal MSE lower bound of $\frac14\lVert y_1-y_2\rVert^2$ caused state matching to hurt (31.9\% vs. 54.9\% output-only on Qwen3 + prose) until a truthful hint was moved earlier (Appendix G, K).

\FloatBarrier\section{Related Work}

\textbf{Joining models.} Model stitching connects early layers of one network to late layers of another (Lenc \& Vedaldi, 2015; Bansal et al., 2021; Moschella et al., 2023; Baek et al., 2025). For language models, Chen et al. (2025) map linear features, Zimmermann \& Boussard (2025) study layer-specific grafts, and Greenhalgh et al. (2026), Ramesh \& Li (2025), and Serdyuk \& Ischenko (2026) pass activations across models without teaching new skills. CALM (Bansal et al., 2024) is closest to our second experiment—joining a key-value memorizer to an arithmetic model—but trains cross-attention after skill learning. We fit a linear map in closed form and freeze it before either skill is taught.

\textbf{Answers or computation.} Thomas (2026) shows that a linear stitch from a larger to a smaller model of the same family transfers already-computed answers rather than computation. Zhang \& Xin (2026) replace all prompt states between Pythia models and observe accuracy collapse. By assigning conflicting or complementary knowledge to each partner after alignment and ablating each side independently, we rule out single-model attribution across five model families with different tokenizers.

\textbf{Information that is present but not usable.} Matching hidden states traces back to FitNets (Romero et al., 2015) and clean-prompt consistency training (Irpan et al., 2025). Prior work distinguishes linearly readable information from information actually used downstream (Ma \& Rui, 2026; Fu et al., 2026). Lin et al. (2026) find that combining two separately learned skills inside a single model fails in one forward pass ($\leq$ 7.6\%) vs. text ($\geq$ 88.2\%), and multi-agent latent communication benchmarks find text generally outperforms latent channels (Tao et al., 2026; Wenzel, 2026). Text remains the stronger channel in our tasks as well whenever the reader can print its result.

\FloatBarrier\section{Conclusion}

One model can read a request for a fact it never learned and another can retrieve that fact from its weights. Beyond retrieval, independently trained LLMs across five model families and 20 directed pairings can compose separately learned computations through a single frozen affine transformation fitted before skill training: full affine ridge reaches 49.5\% average accuracy (vs. 12.6\% with scaled rotation and 0.21\% with output-only training), showing that whole-sequence grafting benefits substantially from greater alignment flexibility than a rigid rotation alone. Crucially, explicit state supervision is not required: training through diverse frozen downstream partners causes compatible digit representations to emerge spontaneously ($>$99\% native Qwen readout) and enables zero-shot composition even on held-out operations—while exposing interfering background changes that a simple automatic token-identity selector largely removes. Together, these findings extend functional evidence for the Platonic Representation Hypothesis beyond static representations to alignable computational interfaces.

\clearpage\section*{References}\begingroup\small\setlength{\parindent}{0pt}\setlength{\parskip}{3pt}

\hangindent=1em\hangafter=1 Baek, D. D., Li, Y., \& Tegmark, M. (2025). Investigating representation universality: Case study on genealogical representations. NeurIPS Workshop.\par

\hangindent=1em\hangafter=1 Bansal, R., et al. (2024). LLM augmented LLMs: Expanding capabilities through composition. ICLR.\par

\hangindent=1em\hangafter=1 Bansal, Y., Nakkiran, P., \& Barak, B. (2021). Revisiting model stitching to compare neural representations. NeurIPS.\par

\hangindent=1em\hangafter=1 Ben Allal, L., et al. (2025). SmolLM2: Data-centric training of a fully open small language model. COLM.\par

\hangindent=1em\hangafter=1 Biderman, S., et al. (2023). Pythia: A suite for analyzing large language models across training and scaling. ICML.\par

\hangindent=1em\hangafter=1 Chen, A., et al. (2025). Transferring linear features across language models with model stitching. NeurIPS.\par

\hangindent=1em\hangafter=1 Cheng, V., et al. (2026). Plato’s Key: The shared geometry of language models. Stanford University.\par

\hangindent=1em\hangafter=1 Fu, H., et al. (2026). DiscoLoop: Looping discrete embeddings and continuous hidden states for multi-hop reasoning. NeurIPS.\par

\hangindent=1em\hangafter=1 Greenhalgh, A. D., et al. (2026). TransLatent: A unified coordinate frame for the shared geometry of residual layer activations in language models. \href{https://arxiv.org/abs/2612.09098}{arXiv:2612.09098}.\par

\hangindent=1em\hangafter=1 Hoerl, A. E., \& Kennard, R. W. (1970). Ridge regression: Biased estimation for nonorthogonal problems. Technometrics.\par

\hangindent=1em\hangafter=1 Huh, M., et al. (2024). The Platonic representation hypothesis. ICML.\par

\hangindent=1em\hangafter=1 Irpan, A., et al. (2025). Consistency training helps stop sycophancy and jailbreaks. \href{https://arxiv.org/abs/2510.27062}{arXiv:2510.27062}.\par

\hangindent=1em\hangafter=1 Lenc, K., \& Vedaldi, A. (2015). Understanding image representations by measuring their equivariance and equivalence. CVPR.\par

\hangindent=1em\hangafter=1 Lin, Y., et al. (2026). When skills fail to compose: Compatibility and retention in language models. \href{https://arxiv.org/abs/2611.34398}{arXiv:2611.34398}.\par

\hangindent=1em\hangafter=1 Loshchilov, I., \& Hutter, F. (2019). Decoupled weight decay regularization. ICLR.\par

\hangindent=1em\hangafter=1 Ma, N., \& Rui, N. (2026). Where’s the plan? Locating latent planning in language models. ICML Workshop.\par

\hangindent=1em\hangafter=1 Merity, S., et al. (2017). Pointer sentinel mixture models. ICLR.\par

\hangindent=1em\hangafter=1 Moschella, L., et al. (2023). Relative representations enable zero-shot latent space communication. ICLR.\par

\hangindent=1em\hangafter=1 Qwen Team. (2024). Qwen2.5 technical report. \href{https://arxiv.org/abs/2412.15115}{arXiv:2412.15115}.\par

\hangindent=1em\hangafter=1 Qwen Team. (2025). Qwen3 technical report. \href{https://arxiv.org/abs/2505.09388}{arXiv:2505.09388}.\par

\hangindent=1em\hangafter=1 Ramesh, V., \& Li, K. (2025). Communicating activations between language model agents. ICML.\par

\hangindent=1em\hangafter=1 Romero, A., et al. (2015). FitNets: Hints for thin deep nets. ICLR.\par

\hangindent=1em\hangafter=1 Schönemann, P. H. (1966). A generalized solution of the orthogonal Procrustes problem. Psychometrika.\par

\hangindent=1em\hangafter=1 Serdyuk, J., \& Ischenko, R. (2026). A shared vocabulary for latent thoughts. \href{https://arxiv.org/abs/2612.24054}{arXiv:2612.24054}.\par

\hangindent=1em\hangafter=1 Smith, D., Mannering, H., \& Marcu, A. (2025). Functional alignment can mislead: Examining model stitching. ICML.\par

\hangindent=1em\hangafter=1 Tao, Y., et al. (2026). LatentCommBench. \href{https://arxiv.org/abs/2612.03355}{arXiv:2612.03355}.\par

\hangindent=1em\hangafter=1 Thomas, R. (2026). Cross-model stitching transfers answers, not computation. Zenodo preprint.\par

\hangindent=1em\hangafter=1 Wenzel, M. (2026). Latent communication between language model agents. \href{https://arxiv.org/abs/2607.14103}{arXiv:2607.14103}.\par

\hangindent=1em\hangafter=1 Zhang, F., \& Nanda, N. (2024). Towards best practices of activation patching. ICLR.\par

\hangindent=1em\hangafter=1 Zhang, P., \& Xin, J. (2026). Auditing answer containment under cross-model activation replacement. \href{https://arxiv.org/abs/2606.03280}{arXiv:2606.03280}.\par

\hangindent=1em\hangafter=1 Zimmermann, B., \& Boussard, M. (2025). Transplanting knowledge: Layer-specific grafting in LLMs. AAAI Workshop.\par

\endgroup\clearpage

\appendix
\section{Training and evaluation of representational compatibility}

We use SmolLM2-1.7B-Instruct, Qwen2.5-1.5B-Instruct and Qwen3-1.7B-Base with plain-text inputs. In the primary grafts the reader processes every token up to its midpoint. We apply the frozen map at each position and pass the sequence to the answerer’s remaining blocks and vocabulary head. The answerer’s lower blocks never see the question.

Experiment 1. The eight attributes are capital, largest city, oldest city, main port, financial center, university town, former capital and rail hub. We draw the cities from the capitals of real countries. The two countries in a training group share no city, and the second assignment moves every city of a country to another attribute. The two training wordings are “What is the largest city of Norolia?” and “For Norolia, name its largest city.” The held-out wording is “Which city serves as the largest city in Norolia?” For each group we update all blocks in the answerer’s upper half for 80 AdamW steps (Loshchilov and Hutter, 2019) on 32 prompts, with batches of eight, learning rate 3 \ensuremath{\times} $10^{-5}$, weight decay 0.01 and gradient norm clipping at 1. The two assignments share a map and reader; their answers differ on every scored question. Calibration uses 4,000 unanswered geography prompts with unrelated subjects and 768 prose excerpts. For the mismatched rotation we pair each geography prompt with one of the same wording about another subject. The prose excerpts keep their correct partners. On the second assignment, the four rows of Table~\ref{tab:1} give a recall of 729, 674, 0 and 1,000 with Qwen2.5 answering and 360, 352, 19 and 631 with SmolLM2.

\textbf{Calibration audit.} The original mismatched rotation in Table~\ref{tab:1} used left padding. Shifting subjects with different token lengths also displaced the aligned positions. We repeated the comparison on all 1,024 questions, pairing different subjects only when the question template, token lengths and token boundaries matched. With the prose pairs kept intact, both Qwen2.5 copies answered correctly on 567 questions with matched names and 500 after shuffling. With the prose removed, the corresponding counts were 484 and 13. The original zero therefore confounds name mismatch with position mismatch. The audit used separate training runs.

Calibration prose. The prose excerpts are the first 10 to 21 words of text lines from the training part of WikiText-2 (Merity et al., 2017). We use 768 excerpts in Experiment 1, 900 for the prose map of Table~\ref{tab:23} and 1,200 for the four task families of Appendix F. The prose rotation of Section 5.6 uses all 5,512 excerpts.

Scaled rotation. This is the map of Plato’s Key (Cheng et al., 2026), built on the orthogonal Procrustes solution (Schönemann, 1966). Let X, Y contain paired midpoint states as centered rows. For the thin decomposition $X^\top Y=U\Sigma V^\top$, we map a reader state $h$ to $\bar y+s(h-\bar x)UV^\top$, where $s=\|Y\|_F/\|X\|_F$. The rectangular map accommodates unequal widths; all its nonzero singular values equal s. The calibration means supply the translation. The operator and fact experiments fit separate rotations. The four-family experiment stores one prose rotation per ordered model pair and reuses its entries across tasks and assignments. Comparing this fit with weighted ridge changes the weighting as well as the geometric constraint. The weighted rotation of Section 5.3 removes that difference. It uses the weights $a_i$ of the ridge map below, both in the means and as factors $\sqrt{a_i}$ on the centered rows of X and Y.

Ridge comparison in the original two-family experiments. Let $x_i$ and $y_i$ denote the two pretrained midpoint states at a common token end. We fit $T(x)=Wx+b$ by minimizing

\[\sum_i a_i\|Wx_i+b-y_i\|_2^2+\rho\|W\|_F^2,\qquad a_i=(\|y_i\|_2+10^{-6})^{-2}.\]

We subtract weighted means, set \ensuremath{\rho} to $10^{-4}$ times the mean diagonal of the weighted centered reader Gram matrix, solve in float32 and restore the intercept. The weights reduce the influence of high-norm target states. We pair token ends within the first 48 tokens per sequence for operators and 64 for the fact experiment. At inference we map all reader positions in order, including those where the answerer would not end a token.

\textbf{Five-family maps and rank correction.} The five-family sweep uses a separate regularization setting. Let $X,Y$ denote the weighted, centered row matrices, using normalized inverse squared target norms and multiplying each row by the square root of its weight. Set $G=X^\top X$, $\rho=0.01\,\mathrm{tr}(G)/d$, and $LL^\top=G+\rho I$, where $d$ is the number of columns of $X$. The ridge matrix is $R=(G+\rho I)^{-1}X^\top Y$. For the diagonal baseline $D$, we fit one nonnegative scale per output coordinate after weighted rotation by least squares. The corrected map is
\[
D+L^{-\top}[L^\top(R-D)]_{32},
\]
where the brackets retain the 32 largest singular components. The rank limit applies to the correction. Each fit restores the intercept from the calibration means.

Generating the examples. We draw distinct two-digit numbers whose digits are in 1–9. We shuffle the 3,240 unordered pairs and randomly orient each pair. The first 512 pairs supply the calibration questions. We alternate among \&\&\&, \#\#\#, \%\%\% and @@@ across pairs. Calibration uses both colors and a uniformly sampled integer from 1,000 through 9,999 as a continuation. A training example for the reader is Red: List 13 and 78. Answer: 8352, and one for the answerer is Red: List 83 and 52. Answer: Apply \#\#\#. Answer: 135, with line breaks around each Answer:. Both end with the stop token. The reader’s lists use four wordings, and the color in the answerer’s examples is random. Blue uses the Red permutation rotated left by four places. In Figure 1, Red maps digits 1 through 9 to 893147526 and Blue to 475268931. Changing only Red to Blue makes the pair 45 and 93, and the correct sum 138. Both readers again decoded the list correctly. Only the graft with state matching gave the correct sum.

We reserve each test pair and its two decoded versions, rejecting overlaps with calibration and earlier reservations. We use 1,024 of the remaining pairs for the answerer and draw reader lists from the rest, excluding decoded overlaps with reserved pairs. Individual numbers can recur. For Table~\ref{tab:20} we reserve all six decoded variants in a common split. This leaves 598, 594 and 572 list examples for the three readers. We verify identical parameter hashes for each reader and each answerer across its three partners.

Optimization. For operators we run 200 AdamW steps with learning rate $10^{-4}$, weight decay 0.01, gradient norm clipping at 1 and batches of 32 lists or 48 operator questions. We use bfloat16 forward computation with float32 trainable parameters on H100 GPUs. In Equation 1, the average includes padded positions. We use identical minibatch draws for paired losses. For state matching alone in the partner-swap and operand-position experiments we use random four-digit suffixes, identical in the coded and clean inputs. For the output-loss comparison, both sequences end with the correct digits.

Scoring. We score greedy next-token predictions on each correct prefix and require agreement through the stop token. Once any prediction differs, that answer cannot be exact. For the operator comparison we test three assignments, each with 128 held-out printed pairs in both colors under four operations. The numbers of questions passing the shared-reader criterion were 676, 944 and 1,012. With the added state target and a scaled rotation, Qwen2.5 answered 505, 668 and 729 of these correctly; Qwen3 answered 509, 418 and 645. With output training alone the corresponding counts were 0, 0 and 0, and 4, 2 and 1. Variation across assignments matters even on lists both readers decode.

\FloatBarrier

\section{Testing compatibility across tokens, maps and answerers}

This appendix covers the runs behind Sections 5.2–5.6, testing whether composition survives changes in tokenization, alignment and recipient model.

Plan. We wrote the plan before the first of these runs and extended it before each later step. We report every run.

\begin{enumerate}

\item We repeated the three assignments of Table~\ref{tab:2} with both symbol sets. With the original symbols, the state-matched grafts came within three answers of Table~\ref{tab:2} in all four cells.

\item On the same three assignments, now with \textasciicircum{}\textasciicircum{}\textasciicircum{}, we compared more ways to fit the map. We used these runs only to choose. Of the rotations fitted on task prompts, the weighted one solved the most questions over both answerers (4,439 of 5,264, against 4,309 for the plain one).

\item We tested all maps on eight new assignments with both symbol sets. We picked the seeds from the order of the operations alone.

\item We reversed the roles and added three more sizes of Qwen2.5. We had planned the sizes as an exploratory step.

\item We fitted maps on prose with line breaks.

\item After the first full draft, we repeated the eight new assignments without the color words in Qwen’s training questions (Appendix D.2).

\end{enumerate}

Scoring. The graft generates up to six tokens and stops at the first one that is not a digit. An answer counts if it is exactly right and ends there with the stop token. As in Section 5, we score the lists that both trained readers print correctly. The output-trained reader prints only 42 of 256 lists in one assignment, so these lists are not a random sample. Scoring the state-matched graft on all 8,192 questions moves no entry of Table~\ref{tab:4} by more than 3.4 points.

\begin{table}[!htbp]
\centering
\caption{Every new assignment. Exact answers (\%) of the state-matched graft. “Lists” counts the lists, out of 256, that both readers print correctly. Sizes are those of Qwen2.5. The last rows give the mean over the eight assignments and its 95\% t interval, cut off at 0 and 100.}
\footnotesize
\setlength{\tabcolsep}{2pt}
\renewcommand{\arraystretch}{1.15}
\resizebox{\linewidth}{!}{\begin{tabular}{@{}rr*{11}{r}@{}}
\toprule
Seed & Lists & \%\%\%, rotation & \multicolumn{5}{c}{\textasciicircum\textasciicircum\textasciicircum, rotation} & \multicolumn{5}{c}{\textasciicircum\textasciicircum\textasciicircum, weighted rotation} \\
\cmidrule(lr){3-3}\cmidrule(lr){4-8}\cmidrule(lr){9-13}
 & & 1.5B & 0.5B & 1.5B & 3B & 7B & Qwen3 & 0.5B & 1.5B & 3B & 7B & Qwen3 \\
\midrule
3001 & 172 & 46.4 & 56.0 & 88.5 & 0.0 & 99.3 & 58.9 & 66.3 & 93.5 & 83.4 & 99.0 & 89.4 \\
3002 & 137 & 91.6 & 73.0 & 94.5 & 0.0 & 99.8 & 50.0 & 92.2 & 91.2 & 73.5 & 99.1 & 69.2 \\
3011 & 101 & 70.3 & 88.6 & 88.9 & 0.0 & 98.3 & 49.5 & 90.8 & 93.3 & 50.0 & 96.8 & 54.7 \\
3013 & 210 & 45.6 & 59.2 & 98.3 & 0.0 & 99.6 & 73.2 & 87.3 & 94.4 & 50.0 & 99.6 & 99.2 \\
3014 & 211 & 63.9 & 63.2 & 73.5 & 0.0 & 99.2 & 84.0 & 79.9 & 71.8 & 74.3 & 98.8 & 96.7 \\
3015 & 256 & 69.7 & 90.6 & 74.8 & 6.9 & 98.7 & 42.7 & 93.6 & 67.8 & 75.6 & 96.7 & 90.4 \\
3018 & 42 & 73.8 & 71.4 & 99.4 & 0.0 & 98.8 & 51.8 & 84.5 & 97.6 & 95.8 & 97.0 & 81.5 \\
3024 & 251 & 71.2 & 61.3 & 96.1 & 1.4 & 99.2 & 68.2 & 86.6 & 90.8 & 90.0 & 99.0 & 84.2 \\
Mean &  & 66.6 & 70.4 & 89.3 & 1.0 & 99.1 & 59.8 & 85.1 & 87.6 & 74.1 & 98.3 & 83.2 \\
95\% low &  & 54.0 & 59.4 & 80.8 & 0.0 & 98.7 & 48.0 & 77.8 & 78.2 & 60.0 & 97.2 & 70.8 \\
95\% high &  & 79.1 & 81.4 & 97.7 & 3.1 & 99.5 & 71.6 & 92.5 & 96.9 & 88.1 & 99.3 & 95.6 \\
\bottomrule
\end{tabular}}
\label{tab:14}\end{table}

\begin{table}[!htbp]
\centering
\caption{What replacing \%\%\% with \textasciicircum{}\textasciicircum{}\textasciicircum{} changes on the eight new assignments. The first two columns give exact answers (\%) on all 5,520 questions. The gains are means over the eight assignments, in points, with 95\% t intervals.}
\small
\setlength{\tabcolsep}{4pt}
\renewcommand{\arraystretch}{1.15}
\begin{tabularx}{\linewidth}{@{}>{\hsize=0.670902\hsize\linewidth=\hsize\raggedright\arraybackslash}X>{\hsize=1.425667\hsize\linewidth=\hsize\raggedleft\arraybackslash}X>{\hsize=0.442186\hsize\linewidth=\hsize\raggedleft\arraybackslash}X>{\hsize=0.442186\hsize\linewidth=\hsize\raggedleft\arraybackslash}X>{\hsize=1.509530\hsize\linewidth=\hsize\raggedleft\arraybackslash}X>{\hsize=1.509530\hsize\linewidth=\hsize\raggedleft\arraybackslash}X@{}}
\toprule
Answerer & Map & \%\%\% & \textasciicircum{}\textasciicircum{}\textasciicircum{} & Gain, all symbols & Gain, third symbol only \\
\midrule
Qwen2.5 & Rotation & 64.9 & 87.5 & 22.7 [7.9, 37.5] & 88.2 [64.9, 111.5] \\
Qwen2.5 & Weighted rotation & 57.2 & 84.9 & 27.0 [10.3, 43.7] & 88.9 [66.4, 111.4] \\
Qwen2.5 & Ridge & 58.3 & 88.5 & 29.6 [14.2, 45.0] & 87.7 [64.0, 111.3] \\
Qwen3 & Rotation & 62.0 & 61.8 & \ensuremath{-}2.3 [\ensuremath{-}20.1, 15.5] & 14.4 [\ensuremath{-}31.5, 60.4] \\
Qwen3 & Weighted rotation & 76.6 & 86.4 & 5.1 [\ensuremath{-}11.0, 21.2] & 18.7 [\ensuremath{-}23.1, 60.5] \\
Qwen3 & Ridge & 83.4 & 96.0 & 10.6 [\ensuremath{-}2.7, 24.0] & 38.8 [7.9, 69.8] \\
\bottomrule
\end{tabularx}
\label{tab:15}\end{table}

With Qwen2.5 the gain is clear for every map (Table~\ref{tab:15}). With Qwen3 the overall gain is smaller than its uncertainty. After the change, 574 of the 690 remaining errors of the Qwen2.5 graft with the rotation fall on \#\#\#. We have no explanation for these.

The first token sets the scale. We made this check after the runs, to explain the failure with Qwen2.5-3B. We ran 1,024 prompts of the calibration format through all six models. The first token, Red or Blue, has by far the largest state (Table~\ref{tab:16}). It makes up 4.4\% of the pairs, but 95 to 96\% of the squared size of the centered answerer states. The plain rotation has one scale for all states, and it takes this scale almost entirely from the first token. How much larger that token is differs from model to model, so its scale does not suit the other states. The accuracies in Table~\ref{tab:16} follow the order of the scales. Five models are few, so we treat this as a likely explanation.

\begin{table}[!htbp]
\centering
\caption{The first token and the scale of the map. The first column divides the median size of the first token’s state by that of all other states. The next two columns divide the scale of each fit by the scale of a fit without the first token. A value below 1 means that the map makes the other states too small.}
\small
\setlength{\tabcolsep}{4pt}
\renewcommand{\arraystretch}{1.15}
\begin{tabularx}{\linewidth}{@{}>{\hsize=1.546875\hsize\linewidth=\hsize\raggedright\arraybackslash}X>{\hsize=0.703125\hsize\linewidth=\hsize\raggedleft\arraybackslash}X>{\hsize=0.937500\hsize\linewidth=\hsize\raggedleft\arraybackslash}X>{\hsize=0.937500\hsize\linewidth=\hsize\raggedleft\arraybackslash}X>{\hsize=0.937500\hsize\linewidth=\hsize\raggedleft\arraybackslash}X>{\hsize=0.937500\hsize\linewidth=\hsize\raggedleft\arraybackslash}X@{}}
\toprule
Answerer & First token / others & Relative scale: rotation & Relative scale: weighted & Exact answers (\%): rotation & Exact answers (\%): weighted \\
\midrule
Qwen2.5-3B & 56 & 0.36 & 0.81 & 1.5 & 73.6 \\
Qwen3-1.7B & 85 & 0.66 & 0.93 & 61.8 & 86.4 \\
Qwen2.5-0.5B & 108 & 0.70 & 0.96 & 69.5 & 85.2 \\
Qwen2.5-1.5B & 207 & 1.47 & 1.02 & 87.5 & 84.9 \\
Qwen2.5-7B & 231 & 1.53 & 1.00 & 99.2 & 98.4 \\
\bottomrule
\end{tabularx}
\label{tab:16}\end{table}

All maps. Table~\ref{tab:17} lists every map we fitted for these runs. All of them were frozen before the codes and operators were assigned.

\begin{table}[!htbp]
\centering
\caption{Exact answers (\%) of the state-matched graft through every map, with \textasciicircum{}\textasciicircum{}\textasciicircum{} as the third symbol. The first two columns use the three assignments of Table~\ref{tab:2} (2,632 questions), the others the eight new ones (5,520 questions). Sizes are those of Qwen2.5. We did not run the cells marked –.}
\footnotesize
\setlength{\tabcolsep}{2pt}
\renewcommand{\arraystretch}{1.15}
\begin{tabularx}{\linewidth}{@{}>{\hsize=2.464580\hsize\linewidth=\hsize\raggedright\arraybackslash}X>{\hsize=0.790774\hsize\linewidth=\hsize\raggedleft\arraybackslash}X>{\hsize=0.790774\hsize\linewidth=\hsize\raggedleft\arraybackslash}X>{\hsize=0.790774\hsize\linewidth=\hsize\raggedleft\arraybackslash}X>{\hsize=0.790774\hsize\linewidth=\hsize\raggedleft\arraybackslash}X>{\hsize=0.790774\hsize\linewidth=\hsize\raggedleft\arraybackslash}X>{\hsize=0.790774\hsize\linewidth=\hsize\raggedleft\arraybackslash}X>{\hsize=0.790774\hsize\linewidth=\hsize\raggedleft\arraybackslash}X@{}}
\toprule
Map fitted on & Three assignments: 1.5B & Three assignments: Qwen3 & Eight new assignments: 0.5B & Eight new assignments: 1.5B & Eight new assignments: 3B & Eight new assignments: 7B & Eight new assignments: Qwen3 \\
\midrule
Task prompts, rotation & 92.1 & 71.6 & 69.5 & 87.5 & 1.5 & 99.2 & 61.8 \\
Task prompts, weighted rotation & 87.7 & 81.0 & 85.2 & 84.9 & 73.6 & 98.4 & 86.4 \\
Task prompts, ridge & 87.9 & 91.4 & 92.0 & 88.5 & 90.7 & 99.4 & 96.0 \\
Task prompts, mismatched rotation & 0.0 & 0.0 & 0.0 & 0.0 & 0.0 & 0.0 & 0.0 \\
Task prompts, mismatched weighted & 0.0 & 0.0 & 0.0 & 0.0 & 0.0 & 0.0 & 0.0 \\
900 lines of prose, rotation & 0.0 & 7.6 & 0.0 & 0.0 & 0.0 & 0.0 & 2.9 \\
900 lines of prose, weighted rotation & 0.0 & 0.0 & 0.0 & 0.0 & 0.0 & 0.0 & 0.0 \\
900 lines of prose, ridge & 0.0 & 1.5 & 0.0 & 0.0 & 0.1 & 0.0 & 0.3 \\
5,512 lines, rotation & 0.0 & 11.4 & 0.0 & 0.0 & 0.0 & 0.0 & 9.9 \\
5,512 lines, weighted rotation & 0.0 & 0.0 & 0.0 & 0.0 & 0.0 & 0.0 & 0.0 \\
5,512 lines, ridge & 0.0 & 0.4 & 0.0 & 0.0 & 1.9 & 0.0 & 0.1 \\
5,512 lines, mismatched rotation & 0.0 & 0.0 & 0.0 & 0.0 & 0.0 & 0.0 & 0.0 \\
5,512 lines, mismatched weighted & 0.0 & 0.0 & 0.0 & 0.0 & 0.0 & 0.0 & 0.0 \\
919 pages, rotation & 0.0 & 11.9 & – & 0.0 & – & 0.0 & 12.1 \\
919 pages, weighted rotation & 0.0 & 0.0 & – & 0.0 & – & 0.0 & 0.0 \\
919 pages, ridge & 0.0 & 1.8 & – & 0.0 & – & 0.0 & 1.4 \\
919 pages, mismatched rotation & 0.0 & 0.0 & – & 0.0 & – & 0.0 & 0.0 \\
\bottomrule
\end{tabularx}
\label{tab:17}\end{table}

Which parts of the prompt can a prose map carry? We split each prompt into the four printed digits, the operator symbol and everything else. One part goes through the prose rotation and the other two through the task rotation (Table~\ref{tab:18}). Wherever the task rotation works, the graft keeps 50 to 97\% of its accuracy when the digits go through the prose rotation, and at most 1\% through the mismatched one. The symbol gives no clear answer, because even a mismatched map leaves 26 to 41\% wherever the task rotation works. The tokens after the symbol probably carry it too. The rest of the prompt is where the prose rotation fails.

\begin{table}[!htbp]
\centering
\caption{Exact answers (\%) when one part of the prompt goes through the prose rotation or its mismatched version. The state-matched reader, the 5,520 questions of Table~\ref{tab:4}.}
\footnotesize
\setlength{\tabcolsep}{2pt}
\renewcommand{\arraystretch}{1.15}
\begin{tabularx}{\linewidth}{@{}>{\hsize=1.463054\hsize\linewidth=\hsize\raggedright\arraybackslash}X>{\hsize=0.886700\hsize\linewidth=\hsize\raggedleft\arraybackslash}X>{\hsize=0.775862\hsize\linewidth=\hsize\raggedleft\arraybackslash}X>{\hsize=1.108374\hsize\linewidth=\hsize\raggedleft\arraybackslash}X>{\hsize=0.775862\hsize\linewidth=\hsize\raggedleft\arraybackslash}X>{\hsize=1.108374\hsize\linewidth=\hsize\raggedleft\arraybackslash}X>{\hsize=1.108374\hsize\linewidth=\hsize\raggedleft\arraybackslash}X>{\hsize=1.108374\hsize\linewidth=\hsize\raggedleft\arraybackslash}X>{\hsize=0.665025\hsize\linewidth=\hsize\raggedleft\arraybackslash}X@{}}
\toprule
Answerer & Task rotation & Four digits: prose & Four digits: mismatched & Symbol: prose & Symbol: mismatched & Everything else: prose & Everything else: mismatched & Whole prompt \\
\midrule
Qwen2.5-0.5B & 69.5 & 35.1 & 0.5 & 27.6 & 26.1 & 7.0 & 0.0 & 0.0 \\
Qwen2.5-1.5B & 87.5 & 72.1 & 0.6 & 52.0 & 31.4 & 8.9 & 0.0 & 0.0 \\
Qwen2.5-3B & 1.5 & 0.5 & 0.1 & 1.3 & 1.0 & 0.0 & 0.0 & 0.0 \\
Qwen2.5-7B & 99.2 & 96.1 & 0.7 & 48.7 & 40.9 & 0.0 & 0.0 & 0.0 \\
Qwen3-1.7B & 61.8 & 37.9 & 0.6 & 32.9 & 29.1 & 38.9 & 0.0 & 9.9 \\
\bottomrule
\end{tabularx}
\label{tab:18}\end{table}

Prose with line breaks. Our prose excerpts are single lines. Every task prompt has four line breaks, and the answer follows the last one. We therefore joined the 5,512 excerpts into 919 pages of six lines and fitted the maps again. On the first three assignments, the rotation fitted on pages solved no question with Qwen2.5 and 312 with Qwen3, against 0 and 301 without line breaks. We repeated the test on the eight new assignments and added Qwen2.5-7B. Both Qwen2.5 models solved no question, and Qwen3 solved 12.1\% instead of 9.9\%. When only everything else went through the new rotation, the graft solved 14.1\% with Qwen2.5-1.5B, 0.0\% with the 7B model and 45.1\% with Qwen3, against 8.9, 0.0 and 38.9\% in Table~\ref{tab:18}. The missing line breaks are therefore not the main reason why the prose rotation fails on whole prompts.

Reversed roles. Here Qwen learns the code and SmolLM2 learns the operators, on the same eight assignments. State matching again makes the difference, but the graft solves at most 50.9\% (Table~\ref{tab:19}). Part of the loss lies in the map, because the plain list does not reach the level of SmolLM2 alone either (98.1 and 98.3\%). With Qwen3 as the reader, output training printed no list correctly in one assignment, so that row counts seven assignments.

\begin{table}[!htbp]
\centering
\caption{Qwen reads and SmolLM2 answers. Exact answers (\%) on eight new assignments with \textasciicircum{}\textasciicircum{}\textasciicircum{} as the third symbol. “Output training” gives the best of the three maps.}
\footnotesize
\setlength{\tabcolsep}{2pt}
\renewcommand{\arraystretch}{1.15}
\begin{tabularx}{\linewidth}{@{}>{\hsize=1.463054\hsize\linewidth=\hsize\raggedright\arraybackslash}X>{\hsize=0.997537\hsize\linewidth=\hsize\raggedleft\arraybackslash}X>{\hsize=0.997537\hsize\linewidth=\hsize\raggedleft\arraybackslash}X>{\hsize=0.997537\hsize\linewidth=\hsize\raggedleft\arraybackslash}X>{\hsize=0.997537\hsize\linewidth=\hsize\raggedleft\arraybackslash}X>{\hsize=0.886700\hsize\linewidth=\hsize\raggedleft\arraybackslash}X>{\hsize=0.886700\hsize\linewidth=\hsize\raggedleft\arraybackslash}X>{\hsize=0.886700\hsize\linewidth=\hsize\raggedleft\arraybackslash}X>{\hsize=0.886700\hsize\linewidth=\hsize\raggedleft\arraybackslash}X@{}}
\toprule
Reader & Questions & State matching: rotation & State matching: weighted & State matching: ridge & Output training & Original reader, plain list: rotation & Original reader, plain list: weighted & Original reader, plain list: ridge \\
\midrule
Qwen2.5-1.5B & 6,996 & 37.7 & 50.9 & 22.4 & 0.2 & 56.5 & 74.4 & 78.1 \\
Qwen3-1.7B & 6,956 & 47.8 & 42.1 & 42.6 & 0.0 & 88.8 & 84.2 & 82.1 \\
\bottomrule
\end{tabularx}
\label{tab:19}\end{table}

\FloatBarrier

\FloatBarrier
\subsection{All 20 directions and the flexibility sweep}
Each row names the reader first. We used SmolLM2-1.7B-Instruct, Qwen2.5-1.5B-Instruct, TinyLlama-1.1B-Chat-v1.0, OLMo-1B and Pythia-1.4B. Means weight each direction equally. The same models contribute to multiple directions. The operator panel uses assignments 4139, 4177 and 4211, each with 128 pairs, two colors and four operations. Each direction includes all 3,072 questions. Rotation uses one global scale. Weighted changes its fitting weights. Diagonal adds per-coordinate output scales. Rank 32 adds a low-rank correction. Ridge fits the full affine map.
\begin{table}[!htbp]\centering\small\textbf{Table B1.} Exact operator accuracy (\%) with state matching. Plain supplies ordinary numbers through ridge. Print uses the output-only reader with ridge.\par\medskip \small\setlength{\tabcolsep}{3pt}\renewcommand{\arraystretch}{1.07}\begin{tabular*}{\linewidth}{@{\extracolsep{\fill}}lrrrrrrr@{}}\toprule
Reader $\to$ Answerer & Rotation & Weighted & Diagonal & Rank 32 & Ridge & Plain & Print \\
\midrule
SmolLM2 $\to$ Qwen2.5 & 96.39 & 97.14 & 96.42 & 97.40 & 97.69 & 98.21 & 0.52 \\
SmolLM2 $\to$ TinyLlama & 0.29 & 86.49 & 44.53 & 92.87 & 93.68 & 94.34 & 0.78 \\
TinyLlama $\to$ SmolLM2 & 0.00 & 0.00 & 0.00 & 23.67 & 79.36 & 85.68 & 0.13 \\
TinyLlama $\to$ Qwen2.5 & 0.00 & 0.00 & 0.00 & 54.20 & 76.69 & 82.49 & 0.00 \\
Qwen2.5 $\to$ TinyLlama & 0.00 & 29.52 & 10.03 & 32.62 & 69.99 & 93.46 & 0.00 \\
SmolLM2 $\to$ OLMo & 0.00 & 35.03 & 27.83 & 60.55 & 60.19 & 61.39 & 0.75 \\
Qwen2.5 $\to$ SmolLM2 & 43.49 & 52.57 & 51.20 & 54.72 & 56.28 & 73.14 & 0.00 \\
Pythia $\to$ TinyLlama & 64.03 & 47.66 & 49.74 & 48.73 & 52.15 & 94.56 & 0.00 \\
SmolLM2 $\to$ Pythia & 0.03 & 11.13 & 24.54 & 48.89 & 49.51 & 49.54 & 0.78 \\
TinyLlama $\to$ Pythia & 13.80 & 32.39 & 33.40 & 46.55 & 48.76 & 50.39 & 0.33 \\
Pythia $\to$ Qwen2.5 & 0.00 & 0.00 & 0.00 & 1.07 & 47.30 & 84.38 & 0.00 \\
Qwen2.5 $\to$ OLMo & 0.16 & 1.50 & 12.21 & 46.39 & 45.12 & 50.88 & 0.23 \\
Pythia $\to$ SmolLM2 & 0.00 & 0.00 & 0.00 & 14.16 & 41.41 & 88.83 & 0.00 \\
TinyLlama $\to$ OLMo & 4.59 & 0.00 & 0.00 & 4.79 & 35.03 & 40.04 & 0.20 \\
Qwen2.5 $\to$ Pythia & 0.00 & 0.42 & 6.18 & 15.98 & 34.24 & 37.70 & 0.26 \\
OLMo $\to$ SmolLM2 & 0.00 & 0.00 & 0.00 & 12.86 & 29.26 & 86.10 & 0.00 \\
OLMo $\to$ TinyLlama & 0.00 & 0.00 & 0.00 & 15.27 & 26.20 & 77.99 & 0.00 \\
Pythia $\to$ OLMo & 29.33 & 0.00 & 0.00 & 4.52 & 22.98 & 58.27 & 0.23 \\
OLMo $\to$ Qwen2.5 & 0.00 & 10.64 & 14.65 & 18.00 & 18.29 & 97.46 & 0.00 \\
OLMo $\to$ Pythia & 0.36 & 0.00 & 0.03 & 1.04 & 5.18 & 32.03 & 0.07 \\
Mean & 12.62 & 20.22 & 18.54 & 34.71 & 49.47 & 71.84 & 0.21 \\
\bottomrule\end{tabular*}\end{table}
\begin{table}[!htbp]\centering\small\textbf{Table B2.} Accuracy (\%) with weighted ridge. The columns give digit recognition, single-digit replacement, full fact recall, both conflicting assignments correct, and matched operator accuracy.\par\medskip \small\setlength{\tabcolsep}{3pt}\renewcommand{\arraystretch}{1.07}\begin{tabular*}{\linewidth}{@{\extracolsep{\fill}}lrrrrr@{}}\toprule
Reader $\to$ Answerer & Digit & Replacement & Facts & Both & Operator \\
\midrule
SmolLM2 $\to$ Qwen2.5 & 100.00 & 75.78 & 65.53 & 43.95 & 97.69 \\
SmolLM2 $\to$ TinyLlama & 99.22 & 76.63 & 5.37 & 0.20 & 93.68 \\
TinyLlama $\to$ SmolLM2 & 100.00 & 76.79 & 38.96 & 15.92 & 79.36 \\
TinyLlama $\to$ Qwen2.5 & 99.48 & 74.09 & 67.87 & 46.58 & 76.69 \\
Qwen2.5 $\to$ TinyLlama & 99.22 & 76.76 & 10.74 & 0.88 & 69.99 \\
SmolLM2 $\to$ OLMo & 99.74 & 52.96 & 6.64 & 0.68 & 60.19 \\
Qwen2.5 $\to$ SmolLM2 & 100.00 & 78.19 & 21.88 & 5.27 & 56.28 \\
Pythia $\to$ TinyLlama & 99.61 & 76.82 & 10.06 & 0.88 & 52.15 \\
SmolLM2 $\to$ Pythia & 100.00 & 40.14 & 25.39 & 7.52 & 49.51 \\
TinyLlama $\to$ Pythia & 100.00 & 39.97 & 37.01 & 13.57 & 48.76 \\
Pythia $\to$ Qwen2.5 & 100.00 & 74.51 & 66.99 & 45.02 & 47.30 \\
Qwen2.5 $\to$ OLMo & 99.61 & 52.86 & 7.52 & 0.29 & 45.12 \\
Pythia $\to$ SmolLM2 & 100.00 & 77.60 & 10.25 & 0.98 & 41.41 \\
TinyLlama $\to$ OLMo & 99.09 & 51.30 & 14.65 & 2.73 & 35.03 \\
Qwen2.5 $\to$ Pythia & 100.00 & 39.62 & 18.16 & 3.12 & 34.24 \\
OLMo $\to$ SmolLM2 & 100.00 & 77.44 & 2.64 & 0.00 & 29.26 \\
OLMo $\to$ TinyLlama & 100.00 & 76.27 & 7.32 & 0.29 & 26.20 \\
Pythia $\to$ OLMo & 99.35 & 52.57 & 8.98 & 1.17 & 22.98 \\
OLMo $\to$ Qwen2.5 & 100.00 & 75.62 & 52.64 & 27.25 & 18.29 \\
OLMo $\to$ Pythia & 100.00 & 39.58 & 32.71 & 10.64 & 5.18 \\
Mean & 99.77 & 64.28 & 25.57 & 11.35 & 49.47 \\
\bottomrule\end{tabular*}\end{table}
\FloatBarrier
\subsection{Reusing a prose map and testing longer outputs}
For each direction we fitted a single ridge map on 768 unrelated prose excerpts and reused it across tasks. The task-specific fits used their own prompts. The two calibration protocols differ in sample count and text distribution. Table B3 compares identical subsets of the evaluation data, with every fourth fact bank (256 questions) and assignment 4139 (1,024 operator questions). Table B4 uses 24 passages under two title assignments. The recipient learned all 24 passages together in 120 upper-half updates. Token accuracy uses correct prefixes and excludes the stop. Exact recall requires the stop. For sequential arithmetic we tested all six ordered pairs of distinct operations from addition, absolute difference and multiplication, with 64 triples on each of three splits. Each model learned its symbol separately over 300 updates. The combined test uses a three-digit placeholder for the intermediate result.
\begin{table}[!htbp]\centering\small\textbf{Table B3.} Task and prose calibration with ridge (\%). Each pair of columns gives task calibration first and prose second.\par\medskip \small\setlength{\tabcolsep}{3pt}\renewcommand{\arraystretch}{1.07}\begin{adjustbox}{max width=\linewidth}\begin{tabular}{@{}lrrrrrrrr@{}}\toprule
Reader $\to$ Answerer & Digit & Prose & Facts & Prose & Plain & Prose & Both steps & Prose \\
\midrule
SmolLM2 $\to$ Qwen2.5 & 100.00 & 98.05 & 62.50 & 36.72 & 99.51 & 0.00 & 99.41 & 0.00 \\
SmolLM2 $\to$ TinyLlama & 98.83 & 77.73 & 4.30 & 0.00 & 93.65 & 0.00 & 91.60 & 0.00 \\
TinyLlama $\to$ SmolLM2 & 100.00 & 100.00 & 36.33 & 0.00 & 88.96 & 0.00 & 80.37 & 0.00 \\
TinyLlama $\to$ Qwen2.5 & 99.61 & 97.66 & 64.06 & 41.02 & 88.28 & 0.00 & 76.66 & 0.00 \\
Qwen2.5 $\to$ TinyLlama & 98.83 & 65.23 & 10.16 & 0.00 & 92.97 & 0.00 & 56.25 & 0.00 \\
SmolLM2 $\to$ OLMo & 100.00 & 45.31 & 3.91 & 12.11 & 62.01 & 0.00 & 61.33 & 0.00 \\
Qwen2.5 $\to$ SmolLM2 & 100.00 & 97.27 & 19.53 & 0.00 & 73.14 & 0.00 & 49.51 & 0.00 \\
Pythia $\to$ TinyLlama & 100.00 & 100.00 & 10.16 & 0.39 & 93.26 & 0.00 & 41.31 & 0.00 \\
SmolLM2 $\to$ Pythia & 100.00 & 90.23 & 19.92 & 9.38 & 50.59 & 0.29 & 50.78 & 0.29 \\
TinyLlama $\to$ Pythia & 100.00 & 99.61 & 33.98 & 19.14 & 51.56 & 0.29 & 50.59 & 0.29 \\
Pythia $\to$ Qwen2.5 & 100.00 & 100.00 & 60.55 & 36.72 & 94.24 & 0.00 & 42.58 & 0.00 \\
Qwen2.5 $\to$ OLMo & 99.61 & 44.14 & 4.69 & 7.03 & 60.16 & 0.00 & 54.59 & 0.20 \\
Pythia $\to$ SmolLM2 & 100.00 & 100.00 & 10.55 & 0.00 & 92.09 & 0.00 & 45.12 & 0.00 \\
TinyLlama $\to$ OLMo & 99.22 & 58.98 & 12.89 & 14.45 & 42.97 & 0.10 & 37.01 & 0.20 \\
Qwen2.5 $\to$ Pythia & 100.00 & 85.55 & 13.67 & 3.52 & 45.90 & 0.29 & 42.19 & 0.10 \\
OLMo $\to$ SmolLM2 & 100.00 & 100.00 & 3.91 & 0.00 & 91.21 & 0.00 & 34.57 & 0.00 \\
OLMo $\to$ TinyLlama & 100.00 & 100.00 & 6.64 & 0.78 & 73.14 & 0.00 & 19.73 & 0.00 \\
Pythia $\to$ OLMo & 99.61 & 80.47 & 9.38 & 8.20 & 58.69 & 0.39 & 27.73 & 0.49 \\
OLMo $\to$ Qwen2.5 & 100.00 & 100.00 & 46.09 & 37.89 & 99.12 & 0.00 & 21.19 & 0.00 \\
OLMo $\to$ Pythia & 100.00 & 100.00 & 29.69 & 32.42 & 43.65 & 0.29 & 2.64 & 0.29 \\
Mean & 99.79 & 87.01 & 23.14 & 12.99 & 74.76 & 0.08 & 49.26 & 0.09 \\
\bottomrule\end{tabular}\end{adjustbox}\end{table}
\begin{table}[!htbp]\centering\small\textbf{Table B4.} Passage and arithmetic accuracy (\%). Each pair of columns gives rotation first and ridge second. Given supplies the intermediate value. Joint requires both operations.\par\medskip \small\setlength{\tabcolsep}{3pt}\renewcommand{\arraystretch}{1.07}\begin{adjustbox}{max width=\linewidth}\begin{tabular}{@{}lrrrrrrrr@{}}\toprule
Reader $\to$ Answerer & Token & Ridge & Exact & Ridge & Given & Ridge & Joint & Ridge \\
\midrule
SmolLM2 $\to$ Qwen2.5 & 82.86 & 80.50 & 14.58 & 4.17 & 0.00 & 98.70 & 0.00 & 4.60 \\
SmolLM2 $\to$ TinyLlama & 17.91 & 11.40 & 0.00 & 0.00 & 0.00 & 88.11 & 0.00 & 4.51 \\
TinyLlama $\to$ SmolLM2 & 27.39 & 82.12 & 0.00 & 6.25 & 0.00 & 77.26 & 0.00 & 2.17 \\
TinyLlama $\to$ Qwen2.5 & 14.35 & 85.08 & 0.00 & 10.42 & 0.00 & 72.66 & 0.00 & 2.17 \\
Qwen2.5 $\to$ TinyLlama & 10.45 & 30.85 & 0.00 & 0.00 & 1.39 & 0.09 & 0.00 & 0.09 \\
SmolLM2 $\to$ OLMo & 11.05 & 5.10 & 0.00 & 0.00 & 0.00 & 58.51 & 0.00 & 2.60 \\
Qwen2.5 $\to$ SmolLM2 & 74.08 & 61.40 & 4.17 & 0.00 & 0.00 & 0.17 & 0.00 & 0.35 \\
Pythia $\to$ TinyLlama & 94.00 & 55.57 & 25.00 & 0.00 & 72.92 & 48.96 & 0.00 & 1.39 \\
SmolLM2 $\to$ Pythia & 13.06 & 50.75 & 0.00 & 0.00 & 0.43 & 48.35 & 0.17 & 1.74 \\
TinyLlama $\to$ Pythia & 70.51 & 74.25 & 4.17 & 8.33 & 8.68 & 55.12 & 0.87 & 0.78 \\
Pythia $\to$ Qwen2.5 & 10.67 & 82.25 & 0.00 & 8.33 & 0.00 & 77.95 & 0.00 & 0.00 \\
Qwen2.5 $\to$ OLMo & 5.20 & 7.58 & 0.00 & 0.00 & 0.00 & 51.13 & 0.00 & 4.25 \\
Pythia $\to$ SmolLM2 & 23.27 & 61.73 & 0.00 & 0.00 & 0.00 & 2.08 & 0.00 & 0.17 \\
TinyLlama $\to$ OLMo & 48.60 & 14.28 & 4.17 & 0.00 & 5.82 & 42.80 & 0.87 & 2.00 \\
Qwen2.5 $\to$ Pythia & 10.39 & 32.21 & 0.00 & 0.00 & 0.26 & 43.84 & 0.17 & 1.91 \\
OLMo $\to$ SmolLM2 & 18.59 & 64.19 & 0.00 & 0.00 & 0.00 & 2.26 & 0.00 & 0.00 \\
OLMo $\to$ TinyLlama & 58.65 & 82.73 & 0.00 & 0.00 & 72.14 & 0.09 & 0.00 & 0.00 \\
Pythia $\to$ OLMo & 15.50 & 66.85 & 0.00 & 6.25 & 57.12 & 48.26 & 1.13 & 1.65 \\
OLMo $\to$ Qwen2.5 & 2.64 & 79.46 & 0.00 & 0.00 & 0.00 & 82.81 & 0.00 & 0.00 \\
OLMo $\to$ Pythia & 63.30 & 73.03 & 0.00 & 10.42 & 23.09 & 33.77 & 0.00 & 0.00 \\
Mean & 33.62 & 55.07 & 2.60 & 2.71 & 12.09 & 46.64 & 0.16 & 1.52 \\
\bottomrule\end{tabular}\end{adjustbox}\end{table}
\FloatBarrier\section{Representation training and the use of computed intermediates}

\subsection{What we change between the two readers}

We start from two identical copies of SmolLM2. Both receive the same examples in the same order. We train the first with next-token cross entropy on the decoded digits and the stop token. For the second, we add one requirement. When it reads Red: List 13 and 78., we want it to form the states that the original SmolLM2 would have formed on Red: List 83 and 52.

Let x be a coded training sequence of length n and x\ensuremath{\ast} the same sequence with the two numbers decoded. Both end with the same correct answer during training. Let hi (x) be the trained reader’s midpoint state at position i, and let h0i (x\ensuremath{\ast} ) be the corresponding state from the frozen original reader. We minimize

\begin{equation}L=L_{\mathrm{output}}+\frac{\lambda}{n}\sum_i w_i\frac{\|h_i(x)-h_i^0(x^*)\|_2^2}{\max(\|h_i^0(x^*)\|_2^2,10^{-6})}.\end{equation}
The sum runs from i = 1 to n.

We weight positions where the token changes five times as much as all others. We use \ensuremath{\lambda} = 0 for output training alone and \ensuremath{\lambda} = 10 for the combined objective. The additional supervision comes entirely from decoded inputs and the original reader. Neither Qwen nor the map participates in the reader’s training.

\subsection{A shorter prompt and a different answerer}

We separately crossed three SmolLM2 readers and three Qwen3 answerers on a common split using a shorter question, state matching alone and one fixed ridge map. The question is Red: Evaluate 13 \#\#\# 78. Return only the integer result. The grafts answered 8,703/9,216 questions correctly. When all eight answers for a printed pair had to be correct, they succeeded in 719/1,152 groups. Changing the color reduced agreement with the original answer to 1.8\%; changing the symbol reduced it to 2/9,216. The comparison varies the reader objective, prompt, map, answerer and split together, so these scores do not isolate the reason for the difference from Table~\ref{tab:26}.

\begin{table}[!htbp]
\centering
\caption{Swapping independently trained halves. Each cell gives exact accuracy (\%) on the same 128 printed pairs under two colors and four operators. The correct answers change with the pairing.}
\small
\setlength{\tabcolsep}{4pt}
\renewcommand{\arraystretch}{1.15}
\begin{tabularx}{\linewidth}{@{}>{\hsize=1.157895\hsize\linewidth=\hsize\raggedright\arraybackslash}X>{\hsize=0.947368\hsize\linewidth=\hsize\raggedleft\arraybackslash}X>{\hsize=0.947368\hsize\linewidth=\hsize\raggedleft\arraybackslash}X>{\hsize=0.947368\hsize\linewidth=\hsize\raggedleft\arraybackslash}X@{}}
\toprule
SmolLM2 reader & Qwen3 answerer: rule set 1 & Qwen3 answerer: rule set 2 & Qwen3 answerer: rule set 3 \\
\midrule
Codebook 1 & 98.7 & 90.5 & 96.3 \\
Codebook 2 & 97.4 & 91.1 & 93.2 \\
Codebook 3 & 95.6 & 91.9 & 95.2 \\
\bottomrule
\end{tabularx}
\label{tab:20}\end{table}

\subsection{How does latent composition compare with an explicit intermediate?}

Table~\ref{tab:21} tests a text-only reconstruction. Perhaps the reader has simply made the decoded digits easy to read off at the four positions occupied by the original numbers. If so, we should be able to recover those digits one at a time and type them into Qwen ourselves. For each of the four positions we averaged the original reader’s normalized states for each digit in the calibration prompts. At test time we took the trained reader’s state at the same position and chose the digit whose average state had the highest cosine similarity. We replaced the four digits in the prompt with these predictions and gave the question to the full Qwen3 model.

\begin{table}[!htbp]
\centering
\caption{Three ways to supply Qwen3 with the decoded numbers. All use the nine pairings in Table~\ref{tab:20}. The second and third rows run Qwen3 from the input layer.}
\small
\setlength{\tabcolsep}{4pt}
\renewcommand{\arraystretch}{1.15}
\begin{tabularx}{\linewidth}{@{}>{\hsize=2.062500\hsize\linewidth=\hsize\raggedright\arraybackslash}X>{\hsize=0.441176\hsize\linewidth=\hsize\raggedleft\arraybackslash}X>{\hsize=0.496324\hsize\linewidth=\hsize\raggedleft\arraybackslash}X@{}}
\toprule
What Qwen3 receives & Original question & One rewording \\
\midrule
Mapped states at the midpoint & 94.4\% & 81.8\% \\
Digits recovered from the reader, as text & 99.4\% & 74.6\% \\
Correct digits supplied directly, as text & 99.6\% & 74.7\% \\
\bottomrule
\end{tabularx}
\label{tab:21}\end{table}

We recovered all four digits in 9,204 of 9,216 trials. On the original wording, this simple procedure outperformed the direct handoff. Wenzel (2026) likewise finds that text is hard to beat. The ordering reversed on one rewording, driven by three pairings that shared the same answerer. The comparison verifies that the decoded value is available as an intermediate and that the intact answerer can use it. The direct graft assesses whether the same information has a usable representation across the frozen interface.

\subsection{Which transferred states contribute causally to the answer?}

Reading the decoded numbers out of the hidden states tells us that they are available. To see whether the answerer actually uses those positions, we ran the trained and original readers on the same coded question. We took the four operand states from one reader and all remaining states from the other, a form of activation patching (Zhang and Nanda, 2024). We applied the same frozen map in each case.

\begin{table}[!htbp]
\centering
\caption{Which states must change? Each column specifies the positions taken from the trained reader. All other positions come from the original reader. Entries are exact accuracy (\%) over three assignments per direction. All grafts use the question of Table~\ref{tab:20}, state matching alone and a ridge map, but separate fits.}
\small
\setlength{\tabcolsep}{4pt}
\renewcommand{\arraystretch}{1.15}
\begin{tabularx}{\linewidth}{@{}>{\hsize=2.210402\hsize\linewidth=\hsize\raggedright\arraybackslash}X>{\hsize=0.685579\hsize\linewidth=\hsize\raggedleft\arraybackslash}X>{\hsize=0.709220\hsize\linewidth=\hsize\raggedleft\arraybackslash}X>{\hsize=0.709220\hsize\linewidth=\hsize\raggedleft\arraybackslash}X>{\hsize=0.685579\hsize\linewidth=\hsize\raggedleft\arraybackslash}X@{}}
\toprule
Reader \ensuremath{\to} answerer & All & Digits only & All except digits & None \\
\midrule
SmolLM2 \ensuremath{\to} Qwen2.5 & 90.1 & 63.3 & 1.1 & 1.0 \\
SmolLM2 \ensuremath{\to} Qwen3 & 87.8 & 58.5 & 0.9 & 0.9 \\
Qwen2.5 \ensuremath{\to} SmolLM2 & 85.6 & 66.3 & 0.8 & 0.9 \\
Qwen3 \ensuremath{\to} SmolLM2 & 38.3 & 61.9 & 0.8 & 0.9 \\
\bottomrule
\end{tabularx}
\label{tab:22}\end{table}

In all four directions, replacing just the trained reader’s operand states with those of the original reader reduced accuracy to about 1\%. Keeping those four states alone recovered much of the performance. With Qwen3 reading for SmolLM2, keeping only those changes actually improved accuracy from 38.3\% to 61.9\%. The rest of the sequence can help or interfere, depending on which model reads first.

Can one position change the answer in a predictable way? In the original Qwen2.5 operator panel we ran the state-matched reader twice, changing only Red to Blue or Blue to Red. We copied just the state at the first digit of the first operand from the alternate-color run. Before scoring, we computed the answer that would follow if exactly that digit had changed its decoded value. On the 3,060 questions where this predicts a different answer, Qwen2.5 produced the predicted counterfactual answer and stopped on 1,677 (54.8\%). Leaving the state alone gave 8/3,060; using alternate-color states shifted across other examples gave 225/3,060. Changing a single operand state can thus change which computation result the graft produces in a specified direction.

How does calibration constrain the compatibility of the prompt? Table~\ref{tab:23} varies the data used for operator calibration. We froze the map before choosing the correct answers. A counterhypothesis is that it only had to learn how the models represented the digits and symbols in particular places in a sentence. To test this, we changed the text used to fit the map, keeping the trained halves and test questions fixed.

\begin{table}[!htbp]
\centering
\caption{Accuracy (\%) on the original operator questions after changing the calibration data. We use the same SmolLM2 readers as in Table~\ref{tab:22}.}
\small
\setlength{\tabcolsep}{4pt}
\renewcommand{\arraystretch}{1.15}
\begin{tabularx}{\linewidth}{@{}>{\hsize=2.235060\hsize\linewidth=\hsize\raggedright\arraybackslash}X>{\hsize=0.418327\hsize\linewidth=\hsize\raggedleft\arraybackslash}X>{\hsize=0.346614\hsize\linewidth=\hsize\raggedleft\arraybackslash}X@{}}
\toprule
What the two models read during calibration & Qwen2.5 & Qwen3 \\
\midrule
1,024 questions with random four-digit continuations & 90.1 & 87.8 \\
128 questions with random four-digit continuations & 77.1 & 79.8 \\
Questions ending just before the answer digits & 47.2 & 46.9 \\
Same symbols, different question wording & 23.2 & 48.8 \\
Ordinary arithmetic signs in place of invented symbols & 17.0 & 19.2 \\
Unrelated prose alone & 0.0 & 0.1 \\
\bottomrule
\end{tabularx}
\label{tab:23}\end{table}

A random continuation cannot tell the model which solution is correct. It can show the map how the two models represent digits as they generate an answer. Removing those positions nearly halved accuracy. This also reduces the number of states available to fit the map. The results support a substantial role for the question format and leave open how much transfer relies on specific token correspondences.

\FloatBarrier

\section{Controls for compatibility after independent skill learning}

\subsection{Six ways to train the reader}

Table~\ref{tab:24} compares six ways to train the reader on three new assignments. A stricter split leaves 568 to 588 training lists here instead of 1,024. The output-trained reader therefore prints fewer lists correctly than in Section 5 (34.2\% against 661 of 768).

\begin{table}[!htbp]
\centering
\caption{What can read the four digits? The linear readout uses the same operand positions in every frozen reader. The graft uses the List and Apply prompt and the scaled rotation. Entries are percentages across three new assignments, with 768 lists and 3,072 operator questions per condition. All readers also learn to print the digits. The reader training is the same for both answerers.}
\small
\setlength{\tabcolsep}{4pt}
\renewcommand{\arraystretch}{1.15}
\begin{tabularx}{\linewidth}{@{}>{\hsize=3.025890\hsize\linewidth=\hsize\raggedright\arraybackslash}X>{\hsize=0.469256\hsize\linewidth=\hsize\raggedleft\arraybackslash}X>{\hsize=0.469256\hsize\linewidth=\hsize\raggedleft\arraybackslash}X>{\hsize=0.566343\hsize\linewidth=\hsize\raggedleft\arraybackslash}X>{\hsize=0.469256\hsize\linewidth=\hsize\raggedleft\arraybackslash}X@{}}
\toprule
Reader training & Print all four & Read out all four & Qwen2.5 graft & Qwen3 graft \\
\midrule
Output training & 34.2 & 97.4 & 0.0 & 1.6 \\
Output training, 250 steps & 40.8 & 97.8 & 0.0 & 1.5 \\
Output training, private digit head & 47.4 & 100.0 & 0.0 & 0.5 \\
State matching, shuffled examples & 99.6 & 100.0 & 1.4 & 0.5 \\
State matching, permuted coordinates & 0.0 & 46.9 & 0.0 & 0.0 \\
State matching & 99.0 & 100.0 & 71.2 & 61.7 \\
\bottomrule
\end{tabularx}
\label{tab:24}\end{table}

The private-head control teaches the reader to make each decoded digit accessible at its operand position. A separately fitted readout recovered every held-out list, yet Qwen2.5 solved none of the operator questions through this reader. Shuffling which clean training example supplied the state target gave another instructive failure: the reader printed nearly every list correctly and the readout recovered every list, but the graft rarely produced the right answer. Matching the corresponding clean example made the answerer much more successful. Giving the reader extra supervision or making digits easy to extract was therefore insufficient. Permuting the target coordinates also broke standalone decoding, so that control alone cannot isolate the role of the coordinates.

\subsection{Does composition survive removing the shared color cue?}

Red and Blue select the reader’s code, and a random color also starts each of Qwen’s training questions. The numbers in those questions are already decoded, so the color says nothing about the code. But the graft might still need a word that both models saw in training. We therefore repeated the comparison with the neutral word Data. The reader’s own questions keep the color, because it selects the code. The maps were still fitted on prompts with both colors.

First three assignments. These runs used \%\%\% as the third symbol. The rotation, the lists and the test questions stayed the same. When only Qwen2.5 trained on Data, the state-matched graft solved 1,603 of the 2,632 questions (60.9\%). When only the reader’s state targets used it, the graft solved 1,744 (66.3\%). With both changes it solved 1,505 (57.2\%), against 1,902 (72.3\%) in the main test. Output training alone gave 0 in every case.

Eight new assignments. With \textasciicircum{}\textasciicircum{}\textasciicircum{} as the third symbol, the graft again worked without the shared word (Table~\ref{tab:25}). Qwen learned the operators just as well from the Data questions. Alone, the two models solved 97.9 and 99.0\% of the plain questions. The weighted rotation and the ridge map gave between 83.9 and 91.2\%. With Qwen2.5-1.5B, single assignments moved by \ensuremath{-}32.5 to +23.7 points, so its small average change says little. With Qwen2.5-7B most of the errors are on \#\#\# (359 of 446, and 512 of 612 with both changes). The color word helps the larger model, but the effect of state matching does not depend on it.

\begin{table}[!htbp]
\centering
\caption{The first word of the training questions. Exact answers (\%) with the rotation on the 5,520 questions of Table~\ref{tab:4}. With Data in both places the two readers print 1,379 lists correctly instead of 1,380, which leaves 5,516 questions. The last column averages the change from the main test over the eight assignments, in points, with a 95\% interval.}
\small
\setlength{\tabcolsep}{4pt}
\renewcommand{\arraystretch}{1.15}
\begin{tabularx}{\linewidth}{@{}>{\hsize=1.081967\hsize\linewidth=\hsize\raggedright\arraybackslash}X>{\hsize=0.991803\hsize\linewidth=\hsize\raggedleft\arraybackslash}X>{\hsize=0.991803\hsize\linewidth=\hsize\raggedleft\arraybackslash}X>{\hsize=0.655738\hsize\linewidth=\hsize\raggedleft\arraybackslash}X>{\hsize=0.655738\hsize\linewidth=\hsize\raggedleft\arraybackslash}X>{\hsize=1.622951\hsize\linewidth=\hsize\raggedleft\arraybackslash}X@{}}
\toprule
Answerer & First word: Qwen’s questions & First word: reader’s targets & State matching & Output training & Mean change \\
\midrule
Qwen2.5-1.5B & Red or Blue & Red or Blue & 87.5 & 0.0 &  \\
Qwen2.5-1.5B & Data & Red or Blue & 86.7 & 0.0 & \ensuremath{-}2.1 [\ensuremath{-}15.8, 11.5] \\
Qwen2.5-1.5B & Data & Data & 85.4 & 0.0 & \ensuremath{-}2.2 [\ensuremath{-}15.4, 11.0] \\
Qwen2.5-7B & Red or Blue & Red or Blue & 99.2 & 0.0 &  \\
Qwen2.5-7B & Data & Red or Blue & 91.9 & 0.1 & \ensuremath{-}6.6 [\ensuremath{-}13.6, 0.3] \\
Qwen2.5-7B & Data & Data & 88.9 & 0.1 & \ensuremath{-}8.5 [\ensuremath{-}16.2, \ensuremath{-}0.8] \\
\bottomrule
\end{tabularx}
\label{tab:25}\end{table}

\subsection{Which experimental conditions limit composition?}

Four choices differ between experiments, and each one moves the score.

\begin{itemize}

\item Prompt. The main test uses the List and Apply prompt of Figure 1. Tables~\ref{tab:20}–\ref{tab:23} use the shorter Evaluate prompt, in which both models split \%\%\% in the same way (Section 5.2). With the ridge map and state matching alone, Qwen2.5 solves 73.0\% with the first prompt and 90.1\% with the second. Without \%\%\% the first figure is 97.0\%.

\end{itemize}

\begin{itemize}

\item Map. With Qwen2.5 the better map depends on the assignments. The rotation gives 72.3\% and ridge 64.8\% in Table~\ref{tab:2}. On the new assignments of Table~\ref{tab:24} they give 71.2 and 81.6\%. With Qwen3 ridge is better in both cases (68.5 against 59.7\%, and 85.0 against 61.7\%). Most of this gap comes from the weights. In Table~\ref{tab:4} the rotation, the weighted rotation and ridge give 61.8, 86.4 and 96.0\% with Qwen3.

\end{itemize}

\begin{itemize}

\item Meaning of the symbols. The graft often misreads \%\%\%. In the one assignment where it means reverse concatenation, the graft with the rotation answers none of its questions. On the new assignments it solves 29.9\% of the \%\%\% questions and 84.9\% of the others with Qwen2.5.

\end{itemize}

\begin{itemize}

\item Direction. With Qwen2.5 reading for SmolLM2, the ridge map and the Evaluate prompt give 85.6\% (Table~\ref{tab:22}). The rotation and the List prompt give 303 of 1,024 on one assignment. Even the plain list gives only 423 there, so the map limits this direction. Table~\ref{tab:19} has eight more assignments.

\end{itemize}

\FloatBarrier

\section{Can learned computations be reused with new partners?}

A stronger test of the shared representational structure is whether a learned computation can be used by several independently fitted partners without recalibrating the interface. We trained three SmolLM2 readers on different codes and three Qwen2.5 answerers on different meanings of the four symbols. We then used each reader with every answerer on the same held-out pairs, with the same prompt as the reader-objective comparison. Every cell used the same rotation. We also verified that each answerer had exactly the same weights across readers.

\begin{table}[!htbp]
\centering
\caption{Nine pairings on the same operator task as the reader-objective comparison. All nine cells share the exact same rotation. Each cell is the percentage of 1,024 operator answers correct with state matching.}
\small
\setlength{\tabcolsep}{4pt}
\renewcommand{\arraystretch}{1.15}
\begin{tabularx}{\linewidth}{@{}>{\hsize=1.549296\hsize\linewidth=\hsize\raggedright\arraybackslash}X>{\hsize=0.816901\hsize\linewidth=\hsize\raggedleft\arraybackslash}X>{\hsize=0.816901\hsize\linewidth=\hsize\raggedleft\arraybackslash}X>{\hsize=0.816901\hsize\linewidth=\hsize\raggedleft\arraybackslash}X@{}}
\toprule
Reader & Rule set 1 & Rule set 2 & Rule set 3 \\
\midrule
Codebook 1 & 60.9 & 83.9 & 67.7 \\
Codebook 2 & 58.1 & 85.4 & 62.3 \\
Codebook 3 & 61.5 & 81.2 & 67.2 \\
\bottomrule
\end{tabularx}
\label{tab:26}\end{table}

With output training alone the nine grafts gave 0/9,216 exact answers. State matching gave 6,434/9,216 (69.8\%), and every pairing worked (58.1–85.4\%; Table~\ref{tab:26}). Most errors again fall on \%\%\%. The grafts solved 27.5, 48.2 and 0.0\% of its questions in the three rule sets. In rule set 1 they also failed on @@@ (18.1\%). Every other symbol reached at least 75.1\%. Replacing the scaled rotation with one ridge map on the same calibration examples gave 81.6\%; the prose-only rotation gave zero. Learning to leave a usable result at the midpoint served several partners, but which map they shared mattered. Lin et al. (2026) report the opposite inside a single model, where swapping in an independently trained partner mostly broke the combination. A separate, shorter prompt with a different split and state matching alone gave 94.4\% across nine Qwen3 pairings with a frozen ridge map (Appendix Table~\ref{tab:20}). Reconstructing the intermediate digits and passing them as text gave 99.4\% on that prompt. The graft shows that emitting the intermediate is optional; text remains a strong way to combine the two skills.

\FloatBarrier

\section{Can the same shared interface support different task families?}

A map calibrated on operator prompts might carry decoded numbers only because it has seen digits and symbols at the right positions. We tested the stronger claim directly. We fitted a rotation on unrelated prose, froze its entries, then trained four separate pairs of skills. No family received a new map. A second calibration sample of equally many aligned positions used all four prompt formats with random continuations. This map, too, stayed fixed across families. Neither map saw any of the assigned meanings or solutions.

The four families are arithmetic, aliases, word rules and records. They ask the reader to (1) decode two digits before the answerer calculates their sum or difference, (2) resolve a name alias before the answerer retrieves a fact about that person, (3) translate a word code before the answerer applies a symbol meaning repeat or give the opposite, and (4) read two record fields in their assigned order before the answerer applies a second ordering rule. Each family starts with fresh copies of the same pretrained models. We compare the graft with a text pipeline that actually generates the reader’s answer and gives that intermediate to the intact answerer.

\begin{table}[!htbp]
\centering
\caption{One frozen rotation per ordered model pair, reused across four task families. Each entry is exact free generation including the stop, pooled over three assignments. Text passes the actual state-matched reader’s printed intermediate to the intact answerer. Prose uses a map fitted on unrelated prose alone. Format uses one map fitted on the prompt formats of all four families. Both maps use equal numbers of paired positions. All entries are percentages.}
\footnotesize
\setlength{\tabcolsep}{2pt}
\renewcommand{\arraystretch}{1.15}
\begin{tabularx}{\linewidth}{@{}>{\hsize=1.305085\hsize\linewidth=\hsize\raggedright\arraybackslash}X>{\hsize=0.949153\hsize\linewidth=\hsize\raggedleft\arraybackslash}X>{\hsize=0.949153\hsize\linewidth=\hsize\raggedleft\arraybackslash}X>{\hsize=0.949153\hsize\linewidth=\hsize\raggedleft\arraybackslash}X>{\hsize=0.949153\hsize\linewidth=\hsize\raggedleft\arraybackslash}X>{\hsize=0.949153\hsize\linewidth=\hsize\raggedleft\arraybackslash}X>{\hsize=0.949153\hsize\linewidth=\hsize\raggedleft\arraybackslash}X@{}}
\toprule
Task family & Qwen2.5 answers: text & Qwen2.5 answers: prose & Qwen2.5 answers: format & Qwen3 answers: text & Qwen3 answers: prose & Qwen3 answers: format \\
\midrule
Arithmetic & 99.7 & 0.0 & 100.0 & 99.7 & 17.7 & 97.6 \\
Aliases & 100.0 & 0.0 & 94.5 & 100.0 & 15.9 & 64.3 \\
Word rules & 99.7 & 0.0 & 80.7 & 99.7 & 68.0 & 93.0 \\
Records & 95.8 & 0.0 & 2.1 & 95.8 & 31.9 & 43.1 \\
\bottomrule
\end{tabularx}
\label{tab:27}\end{table}

The prose rotation let Qwen3 solve 68.0\% of the word-rule questions (Table~\ref{tab:27}). Through that same matrix, the original reader and the output-trained reader each gave zero (Table~\ref{tab:30}). Arithmetic and aliases reached 17.7\% and 15.9\%. On records the state-matched reader scored 31.9\%, below the original reader’s 47.6\%, so the record score alone gives no evidence of useful learned composition. Qwen2.5 gave zero exact answers on all four families through prose; with one format-calibrated rotation it reached 100.0\% on arithmetic, 94.5\% on aliases, 80.7\% on word rules and only 2.1\% on records. A rotation fitted on the same prose with mismatched partners gave zero on all 2,688 questions. The two-stage text pipelines exceeded 95\% in all eight comparisons. For example, in a held-out word question the Red code made lake mean cold. Qwen3 had separately learned that the south rule meant to give the opposite. The prose-calibrated graft answered hot and stopped. The original reader failed on this same question.

Reversing the roles gives an independent check. With Qwen2.5 reading for SmolLM2, the same prose-map entries across all four families and three assignments gave 57.6\% on arithmetic and 32.8\% on word rules. Output training gave 0.0\% and 10.7\%, respectively. Aliases reached only 3.1\%, and on records the original reader scored higher (35.1\% versus 24.7\%). Thus a single prose map can compose more than one kind of skill in this direction, with clear failures on the same test.

A sentence-completion version gives a concrete positive result through prose alone. With Qwen3 answering, the state-matched reader solved 220/288 arithmetic questions (76.4\%) and 165/384 wordrule questions (43.0\%). Through the same prose map within each assignment, the output-trained reader gave 25/288 and 16/384. The mismatched rotation gave zero on both. For arithmetic the three state-matched fits gave 47, 90 and 83 correct out of 96. Thus a map that never saw the benchmark can carry more than one learned intermediate, although it yields quite different accuracies even for two tasks with the same partners. Appendix Table~\ref{tab:32} also reports the aliases, records and Qwen2.5 results.

\FloatBarrier

\section{How does the position of a computed value constrain compatibility?}

The record task exposed a problem with our teaching rule. Suppose the input fields contain 4 and 6, and the reader must reverse them. Its target for the first field is the state produced by reading 6 there. A causal reader at the position of 4 cannot yet see the later 6. Two different right digits following the same prefix can demand different targets from the same reader state (Appendix K). Its final layer can still print 64, and its later positions could in principle communicate that answer. Does the answerer actually need the value earlier?

We placed a truthful copy of the right digit in a labeled hint. We exchanged the positions of that hint and a distractor, keeping the prompt length, tokens, true fields, models and question fixed. Both orders occurred during training. The answerer learned its operation on plain fields with an independently sampled hint. We withheld ten unordered digit pairs and both of their orders per assignment. Table~\ref{tab:28} separates cases where the reader had to reverse the fields from cases where it could leave them alone.

Moving the hint earlier helped reversal more than preservation in every fit. The difference between those two gains ranged from 3.3 to 47.5 percentage points. When tested alone, the state-matched reader printed the correct reversed fields on 524/600 late and 521/600 early trials with each answerer.

\begin{table}[!htbp]
\centering
\caption{Exact answers when the hint appears after or before the fields. Each cell contains 600 trials across five assignments. The same five assignments were used for both answerers. All readers trained with state matching.}
\small
\setlength{\tabcolsep}{4pt}
\renewcommand{\arraystretch}{1.15}
\begin{tabularx}{\linewidth}{@{}>{\hsize=2.968254\hsize\linewidth=\hsize\raggedright\arraybackslash}X>{\hsize=0.555556\hsize\linewidth=\hsize\raggedleft\arraybackslash}X>{\hsize=0.555556\hsize\linewidth=\hsize\raggedleft\arraybackslash}X>{\hsize=0.460317\hsize\linewidth=\hsize\raggedleft\arraybackslash}X>{\hsize=0.460317\hsize\linewidth=\hsize\raggedleft\arraybackslash}X@{}}
\toprule
Reader’s job & Qwen2.5 late & Qwen2.5 early & Qwen3 late & Qwen3 early \\
\midrule
Preserve fields & 600 & 600 & 574 & 557 \\
Reverse fields & 18 & 152 & 30 & 128 \\
Read already reversed fields (control) & 596 & 600 & 600 & 600 \\
\bottomrule
\end{tabularx}
\label{tab:28}\end{table}

The benefit appeared at the handoff even though the reader itself was already good at printing the answer. With a late hint, state matching even hurt. The output-trained reader gave 153 and 111 correct reversals with Qwen2.5 and Qwen3, against 18 and 30 (Appendix K).

Can a single token state change the answer? In an actual trial, the input contained Hint 6. Left 4. Right 6. and the graft correctly returned 64. We ran the reader again with Hint 1 and copied only its state at the digit 4 into the original handoff. The target implied by the false hint, 14, became the greedy answer, including the stop token. The other positions still came from the truthful prompt. Among originally correct early-hint reversals, this intervention produced the specific false-hint answer in 104/152 Qwen2.5 trials and 51/128 Qwen3 trials. Placing the hint late left that earlier state bitwise identical and yielded zero such switches in 48 originally correct trials. This identifies a causal route through one field in this trained graft. Even with an early hint, most reversals still failed. Figure 2 shows the intervention.

\begin{figure}[!htbp]
\centering
\resizebox{\linewidth}{!}{%
\begin{tikzpicture}[x=1cm,y=1cm,font=\small,>=Stealth]
\node[anchor=east] at (0,1.1) {False-hint run};
\node[anchor=east] at (0,0) {Original run};
\node at (1.05,1.1) {\texttt{Hint 1}};
\node[draw=transferblue,fill=transferblue!7,rounded corners] (from) at (3.1,1.1) {\texttt{Left 4}};
\node at (5,1.1) {\texttt{Right 6}};
\node at (1.05,0) {\texttt{Hint 6}};
\node[draw=transferblue,fill=transferblue!7,rounded corners] (into) at (3.1,0) {\texttt{Left 4}};
\node at (5,0) {\texttt{Right 6}};
\draw[->,semithick,transferblue] (from)--(into);
\node[anchor=west,align=left] at (6.25,0.5) {Original prediction: \textbf{64}\\After copying one state: \textbf{14}};
\end{tikzpicture}
}
\caption{The input to the original run still says 6 in both places. We replace only the reader’s hidden state at the digit 4. In this trial, the answer changes exactly as if the digit to be moved into the first field had been 1. Labels and the operator common to both runs are omitted.}
\end{figure}
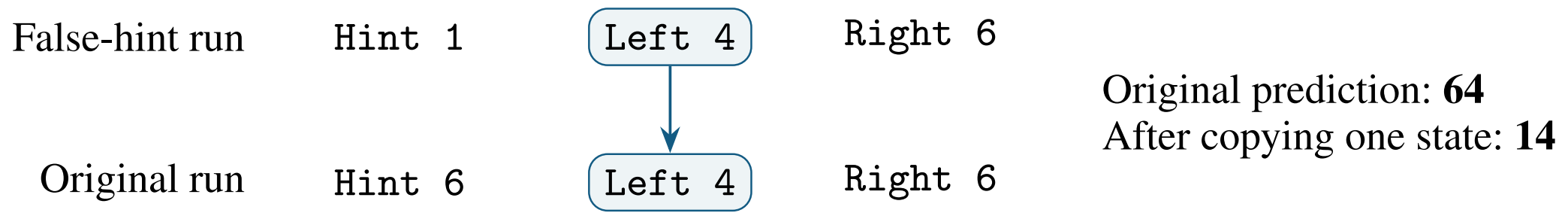

\FloatBarrier

\section{Which representation targets support composition?}

We vary which states contribute to the matching objective to ask how much of the reader’s representation must be preserved for the answerer to use its learned computation. For the follow-up operator experiments we reserved a common set of 128 printed pairs and their decoded versions under all three new codes. This stricter split left 572, 588 and 568 list examples. Absolute standalone scores therefore need not match the original experiment on 1,024 reader examples. The output-trained and state-matched readers within each new assignment see the same data. Unless indicated, tables score every held-out question.

\begin{table}[!htbp]
\centering
\caption{Which target states matter? Exact operator accuracy on all 3,072 questions per answerer. Every reader also learns to print the digits.}
\small
\setlength{\tabcolsep}{4pt}
\renewcommand{\arraystretch}{1.15}
\begin{tabularx}{\linewidth}{@{}>{\hsize=2.047146\hsize\linewidth=\hsize\raggedright\arraybackslash}X>{\hsize=0.521092\hsize\linewidth=\hsize\raggedleft\arraybackslash}X>{\hsize=0.431762\hsize\linewidth=\hsize\raggedleft\arraybackslash}X@{}}
\toprule
State target & Qwen2.5 & Qwen3 \\
\midrule
Full target & 71.2 & 61.7 \\
Equal position weights & 70.0 & 60.5 \\
Prompt positions only & 35.8 & 54.1 \\
Four digit positions only & 1.2 & 25.8 \\
10\% of training lists & 67.5 & 55.1 \\
50\% of training lists & 73.0 & 59.4 \\
\bottomrule
\end{tabularx}
\label{tab:29}\end{table}

Matching only the four operand positions lets the reader print the digits perfectly but gives Qwen2.5 just 1.2\% exact operator accuracy (Table~\ref{tab:29}). Matching the whole prompt through its final colon and newline, while omitting the answer-token positions, raises this to 35.8\%. Matching the complete

training sequence also supervises the positions that follow each decoded digit during reader training. At inference the graft still receives no gold answer. Using the complete target on a randomly selected tenth of the training lists gives 67.5\% for Qwen2.5. These fraction controls also reduce the average weight of the state loss.

\FloatBarrier

\section{What can a task-independent alignment transfer?}

These checks separate limits of the interface from limits of individual skill learning. They identify which aspects of the prompt and intermediate result survive a map fitted independently of the task. Table~\ref{tab:30} breaks down the prose results of Table~\ref{tab:27}. The first column passes text. The others pass states through the prose rotation, and the last one uses its mismatched version.

\begin{table}[!htbp]
\centering
\caption{Which step fails? Exact accuracy in percent. Native: the intact answerer reads the correct intermediate as text. Plain: the original reader reads the correct intermediate. Original, Output and Matched: the original, the output-trained and the state-matched reader read the coded input. Mismatched: the state-matched reader with the mismatched prose rotation.}
\footnotesize
\setlength{\tabcolsep}{2pt}
\renewcommand{\arraystretch}{1.15}
\begin{tabularx}{\linewidth}{@{}>{\hsize=2.376543\hsize\linewidth=\hsize\raggedright\arraybackslash}X>{\hsize=0.648148\hsize\linewidth=\hsize\raggedleft\arraybackslash}X>{\hsize=0.626543\hsize\linewidth=\hsize\raggedleft\arraybackslash}X>{\hsize=0.864198\hsize\linewidth=\hsize\raggedleft\arraybackslash}X>{\hsize=0.648148\hsize\linewidth=\hsize\raggedleft\arraybackslash}X>{\hsize=0.756173\hsize\linewidth=\hsize\raggedleft\arraybackslash}X>{\hsize=1.080247\hsize\linewidth=\hsize\raggedleft\arraybackslash}X@{}}
\toprule
Answerer / task & Native & Plain & Original & Output & Matched & Mismatched \\
\midrule
Qwen2.5 / arithmetic & 100.0 & 0.0 & 0.0 & 0.0 & 0.0 & 0.0 \\
Qwen2.5 / aliases & 100.0 & 0.0 & 0.0 & 0.0 & 0.0 & 0.0 \\
Qwen2.5 / word rules & 100.0 & 0.0 & 0.0 & 0.0 & 0.0 & 0.0 \\
Qwen2.5 / records & 100.0 & 0.0 & 0.0 & 0.0 & 0.0 & 0.0 \\
Qwen3 / arithmetic & 100.0 & 19.4 & 2.1 & 4.9 & 17.7 & 0.0 \\
Qwen3 / aliases & 100.0 & 18.0 & 7.8 & 4.7 & 15.9 & 0.0 \\
Qwen3 / word rules & 100.0 & 59.4 & 0.0 & 0.0 & 68.0 & 0.0 \\
Qwen3 / records & 100.0 & 56.6 & 47.6 & 54.9 & 31.9 & 0.0 \\
\bottomrule
\end{tabularx}
\label{tab:30}\end{table}

How much of the task format must calibration include? We fitted one map on generic prose completions prompted with a reading instruction and another on neutral words placed inside the benchmark’s case and answer fields. We also removed each test family’s prompts from calibration in turn. The leave-one-family-out maps still see the shared case, color and rule syntax. A withheld arithmetic family, for example, can still benefit from digits in the record prompts. Table~\ref{tab:31} reports every family and both answerers at equal calibration budgets within this panel. These maps use 16,651 paired positions instead of 22,981, so the first and last columns differ slightly from Table~\ref{tab:27}.

\begin{table}[!htbp]
\centering
\caption{Can the map work on a task family that calibration left out? Each set of maps uses the same number of paired token positions. Reading pairs a generic continuation instruction with ordinary prose. Scaffold uses neutral fields inside the common case and answer format. Other three omits every prompt from the family being scored. Scores pool three assignments.}
\small
\setlength{\tabcolsep}{4pt}
\renewcommand{\arraystretch}{1.15}
\begin{tabularx}{\linewidth}{@{}>{\hsize=2.426471\hsize\linewidth=\hsize\raggedright\arraybackslash}X>{\hsize=0.639706\hsize\linewidth=\hsize\raggedleft\arraybackslash}X>{\hsize=0.772059\hsize\linewidth=\hsize\raggedleft\arraybackslash}X>{\hsize=0.882353\hsize\linewidth=\hsize\raggedleft\arraybackslash}X>{\hsize=0.639706\hsize\linewidth=\hsize\raggedleft\arraybackslash}X>{\hsize=0.639706\hsize\linewidth=\hsize\raggedleft\arraybackslash}X@{}}
\toprule
Answerer / task & Prose & Reading & Scaffold & Other three & All four \\
\midrule
Qwen2.5 / arithmetic & 0.0 & 0.0 & 0.7 & 95.1 & 100.0 \\
Qwen2.5 / aliases & 0.0 & 1.8 & 16.1 & 12.5 & 96.9 \\
Qwen2.5 / word rules & 0.0 & 6.0 & 8.6 & 2.3 & 78.1 \\
Qwen2.5 / records & 0.0 & 0.0 & 0.0 & 13.2 & 1.4 \\
Qwen3 / arithmetic & 17.7 & 21.5 & 0.7 & 91.0 & 97.9 \\
Qwen3 / aliases & 18.2 & 18.2 & 7.3 & 11.2 & 64.3 \\
Qwen3 / word rules & 64.3 & 57.8 & 2.6 & 0.0 & 94.5 \\
Qwen3 / records & 33.7 & 24.7 & 0.0 & 38.5 & 38.9 \\
\bottomrule
\end{tabularx}
\label{tab:31}\end{table}

With the arithmetic family omitted from calibration, the graft still reached 95.1\% on Qwen2.5 and 91.0\% on Qwen3. The remaining families included numerical record fields. The corresponding word-rule scores when word prompts were omitted fell to 2.3\% and 0.0\%. Exposure to a neighboring format can support a genuinely held-out family, but sharing the outer question structure alone does not guarantee transfer.

Can prose-like task wording close the gap? We rewrote the training and test examples as sentence completions, retrained the components independently and again tested the frozen prose rotation. For example, the input names an entry in a book, describes its fields and asks what the result is under a given rule. This changes how the components learn as well as how they are tested. Table~\ref{tab:32} compares the resulting graft with its actual text pipeline.

\begin{table}[!htbp]
\centering
\caption{What changes if the same four steps are taught and tested as sentence completions? Each “prose” column gives exact accuracy, including the stop, with the prose-only rotation. Each protocol has three independent task assignments. Text is the pipeline using the actual trained reader on the sentence format.}
\small
\setlength{\tabcolsep}{4pt}
\renewcommand{\arraystretch}{1.15}
\begin{tabularx}{\linewidth}{@{}>{\hsize=1.502732\hsize\linewidth=\hsize\raggedright\arraybackslash}X>{\hsize=0.956284\hsize\linewidth=\hsize\raggedleft\arraybackslash}X>{\hsize=0.956284\hsize\linewidth=\hsize\raggedleft\arraybackslash}X>{\hsize=0.792350\hsize\linewidth=\hsize\raggedleft\arraybackslash}X>{\hsize=0.792350\hsize\linewidth=\hsize\raggedleft\arraybackslash}X@{}}
\toprule
Task family & Qwen2.5 prose & Qwen2.5 text & Qwen3 prose & Qwen3 text \\
\midrule
Arithmetic & 0.0 & 99.7 & 76.4 & 99.7 \\
Aliases & 0.0 & 97.9 & 14.6 & 97.9 \\
Word rules & 7.3 & 100.0 & 43.0 & 100.0 \\
Records & 0.0 & 99.0 & 24.0 & 99.0 \\
\bottomrule
\end{tabularx}
\label{tab:32}\end{table}

The reader sees a case identifier, a Red or Blue code, and the input. The graft also receives the answerer’s rule symbol. The identifier never determines a correct answer. Reader and answerer train on separate contexts for 200 and 180 AdamW steps, respectively, with the same block choices and learning rate as the main task. In the number and record tests we reserve six ordered pairs and exclude each test pair and its decoded versions from answerer training. We exclude coded reader pairs that would reach a reserved native pair. For aliases and word meanings, the underlying names and concepts must recur. Test case identifiers are new. Each test crosses the inputs with two colors, two rule symbols and four nuisance identifiers. This gives 96 number and record questions, or 128 alias and word questions per assignment; repeated contexts do not constitute independently learned skills. We rerun each family under three assignments. The word codes assign new meanings to familiar tokens. In the reverse-direction control we changed two alias strings to ensure that each code word and its corresponding plain name occupy one reader token. The same reverse prose map had identical hashes in all three fits. Changing the rule instruction from Apply to Use rule yielded 63.5\% on arithmetic, 2.6\% on aliases, 25.3\% on words and 22.9\% on records. The output vocabulary is unrestricted. Scoring requires greedy generation of the correct string, including its initial space, followed by the stop token.

Does the result depend on the cut or model family? On one of the new assignments, joining SmolLM2 to Qwen2.5 after a quarter, half or three quarters of their blocks yielded 0, 624 and 625 exact answers out of 1,024 with state matching. Even giving the original reader the correct plain numbers yielded zero at the quarter cut. At the midpoint, substituting Pythia-410M (Biderman et al., 2023) as reader yielded zero with coded or clean inputs, although the intact Qwen2.5 solved 1,010/1,024 plain questions in that fit. Reversing the SmolLM2–Qwen2.5 direction gave 303/1,024 with state matching. These single-assignment checks distinguish a poor map from failure by the answerer to learn its own task.

Actual text generation and preservation. We refitted the six original configurations and decoded one token at a time, retokenizing the prefix at each step. On the 2,632 shared-success questions, the two Qwen2.5 grafts gave 0 and 1,901 exact answers, within one answer of Table~\ref{tab:2}. With Qwen3 the counts were 7 and 1,573. Passing the actual printed digits to the full native answerer gave 2,572 and 2,616 correct for Qwen2.5 and Qwen3, respectively, for either reader. These results establish that the loss of accuracy is specific to the internal handoff. Repeated bfloat16 fits and batching can change individual predictions. Over all questions, free generation and scoring on the correct prefixes disagreed on at most 6/3,072 items within any one rerun on the original wording. We also evaluated each intact adapted model on 64 unrelated held-out prose prefixes. Relative to the frozen model, mean next-token loss rose by 0.021 nats per token for the output-trained reader and 0.054 for the state-matched reader. The changes for the two answerers were 0.004 (Qwen2.5) and 0.054 (Qwen3). These short tests measure a limited training cost to ordinary language prediction.

Does it generalize to longer operands? We kept one code and rule assignment and varied the reader optimizer seed three times. On the fixed two-digit benchmark the state-matched graft solved 582, 624 and 683 questions out of 1,024; output training solved none. We then generated a separate test set with one-, two- and three-digit operands. The state-matched graft solved 872, 959 and 10 questions out of 1,536 at the three lengths. The intact answerer given plain inputs solved 1,101, 1,521 and 606. The reader itself decoded both three-digit numbers on only 15/384 lists. These repeated fits use the same test strings and answerer. Difficulty extends to both components on the longer inputs.

Does a prose map carry anything at all? In a separate calibration experiment, we held one prose rotation fixed and changed only what the answerer learned: 1,000 assigned facts about 250 named agents, 24 memorized stories, or the four operators. With SmolLM2 reading for Qwen2.5, it retrieved 257/1,000 fact tokens and reproduced 2/24 passages exactly; it solved 0/1,024 operator questions. A single pooled rotation exposed to the three formats, fitted to the same number of token positions, gave 364/1,000, 0/24 and 925/1,024, respectively. With Qwen3 answering the corresponding prose scores were 345/1,000, 5/24 and 0/1,024. These fact and passage tests check retrieval through the map, whereas the four-family experiment trains a reader skill as well.

Was the answer present before the model failed to stop? We rescored free generation from the prose-calibrated graft, allowing extra text after the correct answer. With Qwen2.5 answering, 147/288 arithmetic responses and 182/384 word-rule responses began with the full target string; 21/384 alias and 51/288 record responses did so. None was exact with the required stop. This permissive measure also accepts a target such as 1 at the start of 12. The mismatched prose rotation never produced the target at the start of a response, in 2,688 questions across both answerers. Zero exact accuracy can therefore conceal a useful prediction of the beginning. It remains open whether the model would give an unambiguous standalone answer, and we did not score the original reader in this way.

Would more prose suffice? The primary prose map used 22,981 aligned positions for Qwen2.5. For one assignment we instead used all 5,512 available excerpts, yielding 105,343 aligned positions. Qwen2.5 still returned zero exact answers on each of the four families. With Qwen3 on the same assignment, expanding the prose sample changed the numbers of exact answers from 50 to 55 on arithmetic, 33 to 20 on aliases, 99 to 95 on word rules, and 39 to 45 on records. A larger sample alone gave no consistent improvement on this check.

Why is record ordering a demanding control? On some inputs the two requested reversals cancel, so raw accuracy can credit a reader that simply passes the fields in their original order. There is also a causal limit to the state target: when the later field belongs first, the reader has yet to see it at the first field’s position. It could still encode the answer farther along the sequence. A failure here cannot identify a unique bottleneck; the graft on plain input and the original reader are essential comparisons.

\FloatBarrier

\section{A limit of composition on a two-hop graph task}

The graph task tests whether the representational compatibility seen on numbers also supports a learned multi-step computation with an intermediate that is absent from the input tokens. Each graph contains two disjoint two-link chains in shuffled edge order. Given a starting node, the reader must name the destination two links away. Qwen2.5 learns two rules for labeling a written destination. In its training prompts the destination is sampled independently of the graph. Each component trains for 200 steps on 1,536 graphs. We test on 256 new graphs per assignment, withholding all edge reorderings. Each destination and label is a single token; this diagnostic scores the first token.

\begin{table}[!htbp]
\centering
\caption{Following two links, then labeling the destination. The same 768 held-out graphs generate 1,536 labeling questions. Each reader is paired with the same fitted answerer within an assignment.}
\small
\setlength{\tabcolsep}{4pt}
\renewcommand{\arraystretch}{1.15}
\begin{tabularx}{\linewidth}{@{}>{\hsize=1.559055\hsize\linewidth=\hsize\raggedright\arraybackslash}X>{\hsize=0.866142\hsize\linewidth=\hsize\raggedleft\arraybackslash}X>{\hsize=0.866142\hsize\linewidth=\hsize\raggedleft\arraybackslash}X>{\hsize=0.708661\hsize\linewidth=\hsize\raggedleft\arraybackslash}X@{}}
\toprule
Reader training & Correct destination & Handoff as text & Handoff at midpoint \\
\midrule
Output training & 768/768 & 1,536/1,536 & 182/1,536 \\
Add state matching & 735/768 & 1,470/1,536 & 204/1,536 \\
\bottomrule
\end{tabularx}
\label{tab:33}\end{table}

The output-trained reader solved every graph through text. Through the map it solved 11.8\%, and the state-matched reader solved 13.3\%. Both are close to the 12.5\% uniform guess rate. Filling in the correct destination before running the original reader through the same rotation gave 1,536/1,536. The map could carry the written destination. Teaching the reader to match those states when the destination was unknown did little to transmit its inferred answer.

\FloatBarrier

\section{Prospective tests of the boundaries of composability}

We test three implications of the composition result: whether the reader can put an inferred value at a position the partner uses, whether several independently trained readers can contribute to one computation, and whether compatibility on an already available intermediate predicts compatibility after skill learning. Which part of the teaching signal is impossible to match? Consider two equally likely records with the same prefix through Left 4, followed by different right digits. Before either digit appears, any deterministic causal reader produces the same vector $h$ at the 4. Let $y_1$, $y_2$ be the two teacher states at that position when the digits are already reversed. The least possible mean squared error across the two records is

\[\min_h\tfrac12(\|h-y_1\|^2+\|h-y_2\|^2)=\tfrac14\|y_1-y_2\|^2.\]

The minimizing vector is the midpoint of the targets. This elementary bound concerns unweighted error at one position. With an early truthful hint the two prefixes differ, so this particular obstruction disappears. The bound places no limit on the accuracy of a partner that can use a later state. The patch experiment tests whether the trained partner actually depends on the earlier one.

Training and scoring for the position intervention. We fitted a separate scaled Procrustes map on 1,024 randomly filled templates before assigning the color and operator rules. We trained three lower reader blocks and two upper answerer blocks for 200 AdamW steps each. Each model received 1,536 examples drawn from the same training operand pool. The reader saw truthful hints. The answerer saw uninformative hints and learned on plain operands. Within each fit we crossed 20 held-out ordered pairs with two color rules, two answerer rules and three distractors. We used the same training examples and initialization for the output-trained and state-matched readers. The comparison of early and late prompts changes both the position of the hint and the position of the distractor. Both are labeled. The study tests a deliberately redundant input and a position-specific teaching objective. With a false hint, we scored the exact two digits and the stop token implied by using that hint as the decoded first digit. On reversal trials with an early hint, replacing the entire input hint elicited that answer on 174/600 Qwen2.5 and 116/600 Qwen3 trials. Patching only the state at the left digit elicited it on 180 and 105 trials, respectively. The patch was applied at the reader midpoint on the original input, before the map. We scored each candidate by requiring greedy agreement along its entire prefix, including stopping. The batched candidate scorer and free generation disagreed on two of 600 Qwen2.5 late-hint reversal trials in aggregate (20 versus 18 correct), despite an unchanged patched state. We report the corresponding scorer for each comparison. Without state matching, the early versus late reversal counts were 125 versus 153 on Qwen2.5 and 124 versus 111 on Qwen3. Position alone did not consistently rescue an output-trained reader.

Across the five shared assignments the early-minus-late improvement on reversal relative to preservation was positive for both answerers every time. The five paired assignment averages were +31.3, +8.8, +5.8, +36.3 and +21.7 percentage points in seed order (approximately). A two-sided sign test on five shared assignments gives p = 0.0625. The 2,400 trials reuse these fits.

Can two readers each supply one part of the answer? Each of two SmolLM2 copies learned a different alias dictionary. Qwen separately learned a table assigning a color to every ordered pair of eight people. Each row and column contains every color once, so either name alone leaves eight possible answers. We gave both readers the same two aliases. In a fixed Qwen template with blank name fields, we replaced the first and second name states with the translated states from readers A and B, respectively. Then we switched their roles on the identical prompt. The positional router was supplied. The rotation used random names and colors in the same prompt form before the dictionaries and route values were assigned. We scored both answers together on items where all four reader combinations (AB, BA, AA and BB) required distinct colors. Four assignments supplied 137 such items per answerer. With the format-calibrated rotation the two translated field states gave both correct colors on 0/137 items for Qwen2.5 and 1/137 for Qwen3. Transferring longer segments gave 3/137 and 1/137. With the prose rotation the two field states scored 0/137 and 4/137. In the identical blank template, substituting the answerer’s own states for the correct names gave 107/137 and 120/137. Passing the names actually printed by the readers into the intact answerer gave 137/137 for each model. The lookup and the division of labor worked through text. Success with a single reader did not extend to freely combining different readers’ field states.

Can we forecast success before training the reader? We trained the answerer, then gave the original reader the correct written intermediate. We used exact accuracy through the map as a forecast of eventual graft accuracy. No reader update or fitted forecasting coefficient was used at this point. We measured the forecast on alternating reserved pairs or vocabulary entries and evaluated the subsequently trained reader on the other entries. This requires both labeled calibration examples and a fitted partner. We evaluated six fresh assignments, four task families, two Qwen answerers and both maps of Table~\ref{tab:27}. Each of the 96 cells receives equal weight (Table~\ref{tab:34}). The maps were byte-identical to those in the historical comparison.

\begin{table}[H]
\centering
\caption{Predicting the eventual accuracy of a state-matched graft. Historical means use three earlier fits for the same task, answerer and map. The second column is mean absolute error in percentage points. The third counts correct classifications of whether exact accuracy reaches 50\%.}
\small
\setlength{\tabcolsep}{4pt}
\renewcommand{\arraystretch}{1.15}
\begin{tabularx}{\linewidth}{@{}>{\hsize=2.109023\hsize\linewidth=\hsize\raggedright\arraybackslash}X>{\hsize=0.327068\hsize\linewidth=\hsize\raggedleft\arraybackslash}X>{\hsize=0.563910\hsize\linewidth=\hsize\raggedleft\arraybackslash}X@{}}
\toprule
Forecast & Error (pp) & Classified correctly \\
\midrule
Intact answerer on the correct intermediate & 56.2 & 45/96 \\
Original reader on the coded input & 36.6 & 53/96 \\
Original reader on the correct intermediate & 10.5 & 84/96 \\
Historical mean of the trained graft & 9.2 & 85/96 \\
\bottomrule
\end{tabularx}
\label{tab:34}\end{table}

The correct intermediate was informative when compared with the original reader on the actual input. The historical mean was more accurate overall and won on three of six assignment averages. Selecting the map by the clean-input forecast gave 71.7\% downstream accuracy, the same as always choosing the format map. This experiment supports using the clean input as a diagnostic when a comparable history is unavailable. It provides no evidence of a better map-selection policy here.
\FloatBarrier
\section{Emergent compatibility without explicit state supervision}
\subsection{Training through frozen partners}
For each assignment we reserve the printed test pairs and their decoded versions as in Appendix A. We fit the scaled rotation on 1,024 unanswered List and Apply prompts with random continuations before teaching either model. We use \texttt{\&\&\&}, \texttt{\#\#\#}, \texttt{\textasciicircum{}\textasciicircum{}\textasciicircum{}} and \texttt{@@@}. Each recipient learns its operator meanings on 4,096 plain examples. Each partner is a copy of SmolLM2 with its own operator assignment. We train the two blocks immediately above each model's midpoint for 200 AdamW steps with batches of 48, then freeze them.

For Table~\ref{tab:11} we cyclically shift the recipient's four meanings by one, two or three positions. The single-partner condition uses the first shift. In the three-partner condition we draw one shift uniformly per update. The same coded input can therefore require three different final answers. The reader receives no partner identifier. We update only its first three blocks for 600 AdamW steps, using batches of 32, learning rate \(10^{-4}\), weight decay 0.01 and gradient clipping at 1. The loss is cross-entropy on the selected partner's correct final answer and stop. Reverse concatenation and interleaving reveal the decoded digits in a different order. The reader receives no separate decoding loss.

We score exact answers including termination. Each assignment has 128 pairs, two colors and four symbols. To isolate the contribution of the operand states, we run the original and trained readers on the identical coded input. We substitute the four trained digit states into the original sequence before mapping it. The complementary control substitutes every other position. A separate nearest-centroid classifier uses Qwen's native midpoint states at the operand positions in 1,024 plain training prompts. Each digit occurs in four operator contexts per list. The probe never enters training.

\begin{table}[H]
\centering
\caption{Exact answers out of 1,024 for one or three partners and the two interventions on the three-partner reader. Probe counts correct digits out of 4,096. Table~\ref{tab:11} uses assignments 4139, 4177 and 4211. Earlier assignments are included for comparison.}
\footnotesize\setlength{\tabcolsep}{3pt}\renewcommand{\arraystretch}{1.04}
\begin{tabular*}{\linewidth}{@{\extracolsep{\fill}}lrrrrrr@{}}
\toprule
Recipient & Seed & One & Three & Digits & Other & Probe \\
\midrule
Qwen2.5-1.5B & 3001 & 11 & 622 & 700 & 2 & 4096 \\
Qwen2.5-1.5B & 3002 & 0 & 0 & 606 & 0 & 4096 \\
Qwen2.5-1.5B & 3011 & 460 & 445 & 767 & 1 & 4096 \\
Qwen2.5-1.5B & 4139 & 0 & 87 & 770 & 0 & 4084 \\
Qwen2.5-1.5B & 4177 & 0 & 654 & 757 & 7 & 4096 \\
Qwen2.5-1.5B & 4211 & 0 & 573 & 833 & 8 & 4096 \\
\addlinespace[2pt]
Qwen3-1.7B & 3001 & 204 & 276 & 415 & 3 & 4096 \\
Qwen3-1.7B & 3002 & 6 & 356 & 678 & 8 & 4096 \\
Qwen3-1.7B & 3011 & 249 & 252 & 345 & 2 & 4096 \\
Qwen3-1.7B & 4139 & 26 & 477 & 658 & 16 & 4000 \\
Qwen3-1.7B & 4177 & 4 & 449 & 501 & 9 & 4096 \\
Qwen3-1.7B & 4211 & 173 & 747 & 741 & 15 & 4096 \\
\addlinespace[2pt]
Qwen2.5-0.5B & 4139 & 22 & 189 & 305 & 14 & 4084 \\
Qwen2.5-0.5B & 4177 & 2 & 319 & 535 & 3 & 4096 \\
Qwen2.5-0.5B & 4211 & 7 & 252 & 364 & 8 & 4096 \\
\bottomrule
\end{tabular*}
\label{tab:35}\end{table}

\FloatBarrier
\subsection{Holding out an operation}
We exclude one operation from all three SmolLM2 partners and all coded training examples in each run. Each partner assigns three meanings to four symbols, repeating one meaning. Across partners each symbol receives all three available meanings. Qwen still learns all four. The exclusion applies to task training. Pretraining exposure is uncontrolled. We score the symbol that requests the omitted operation on 256 coded lists. For a specificity check we also score the omitted answer under the other symbols, excluding coincident answers. The two recipient jobs independently refit each reader. Eight of twelve paired reader weight hashes agree.

\begin{table}[H]
\centering
\caption{All 24 holdouts. Entries count exact answers out of 256. Coded and Plain use the untrained reader on the coded and decoded prompts. Full uses the trained reader. Reverse denotes reverse concatenation.}
\footnotesize\setlength{\tabcolsep}{3pt}\renewcommand{\arraystretch}{1.04}
\begin{tabular*}{\linewidth}{@{\extracolsep{\fill}}lrrrrrrr@{}}
\toprule
Recipient & Seed & Omitted & Coded & Plain & Full & Digits & Other \\
\midrule
Qwen2.5 & 4139 & Reverse & 0 & 256 & 0 & 0 & 0 \\
Qwen2.5 & 4139 & Interleave & 0 & 252 & 7 & 237 & 0 \\
Qwen2.5 & 4139 & Add & 3 & 250 & 0 & 224 & 0 \\
Qwen2.5 & 4139 & Abs. diff. & 13 & 246 & 0 & 175 & 0 \\
Qwen2.5 & 4177 & Reverse & 0 & 253 & 6 & 40 & 0 \\
Qwen2.5 & 4177 & Interleave & 0 & 250 & 1 & 181 & 0 \\
Qwen2.5 & 4177 & Add & 1 & 253 & 0 & 92 & 0 \\
Qwen2.5 & 4177 & Abs. diff. & 7 & 216 & 0 & 179 & 0 \\
Qwen2.5 & 4211 & Reverse & 0 & 256 & 113 & 118 & 0 \\
Qwen2.5 & 4211 & Interleave & 0 & 256 & 9 & 238 & 0 \\
Qwen2.5 & 4211 & Add & 5 & 254 & 0 & 6 & 0 \\
Qwen2.5 & 4211 & Abs. diff. & 8 & 248 & 0 & 93 & 0 \\
\addlinespace[2pt]
Qwen3 & 4139 & Reverse & 0 & 71 & 0 & 0 & 0 \\
Qwen3 & 4139 & Interleave & 0 & 250 & 0 & 177 & 0 \\
Qwen3 & 4139 & Add & 3 & 256 & 202 & 252 & 3 \\
Qwen3 & 4139 & Abs. diff. & 13 & 254 & 216 & 231 & 13 \\
Qwen3 & 4177 & Reverse & 0 & 231 & 3 & 6 & 0 \\
Qwen3 & 4177 & Interleave & 0 & 104 & 2 & 59 & 0 \\
Qwen3 & 4177 & Add & 2 & 235 & 63 & 83 & 2 \\
Qwen3 & 4177 & Abs. diff. & 8 & 253 & 137 & 142 & 5 \\
Qwen3 & 4211 & Reverse & 0 & 255 & 101 & 166 & 0 \\
Qwen3 & 4211 & Interleave & 0 & 209 & 1 & 79 & 0 \\
Qwen3 & 4211 & Add & 5 & 256 & 93 & 125 & 4 \\
Qwen3 & 4211 & Abs. diff. & 9 & 252 & 18 & 123 & 1 \\
\bottomrule
\end{tabular*}
\label{tab:36}\end{table}

\FloatBarrier
\subsection{Partner diversity and prose replay}
For the remaining tests we use Qwen2.5-1.5B. We choose the replay weight and activation-change threshold on assignment 4139. Assignments 5317 and 5393 supply the 2,048 questions in Table~\ref{tab:12}. All tests hold out one operation per run. Each larger partner pool retains the smaller pool. We start with the three cyclic assignments and sample additional distinct assignments without replacement, requiring all three available meanings in each. The distribution of meanings per symbol can change with pool size. Each reader receives 600 steps. Training additional partners increases preparation cost.

For replay, we add the mean squared distance between trained and original midpoint states on eight unrelated excerpts per step, sampled from 512 WikiText excerpts. We normalize each squared distance by the squared norm of the original state and average over nonpadding positions. The penalty weights are 1 and 10. The reader still sees 32 coded examples per update. Replay uses no decoded inputs.

\begin{table}[H]
\centering
\caption{Exact answers out of 256 by number of partners. R1 and R10 add prose replay to the three-partner reader.}
\footnotesize\setlength{\tabcolsep}{3pt}\renewcommand{\arraystretch}{1.04}
\begin{tabular*}{\linewidth}{@{\extracolsep{\fill}}lrrrrrrrrr@{}}
\toprule
Seed & Omitted & 1 & 2 & 3 & 4 & 8 & 16 & R1 & R10 \\
\midrule
4139 & Reverse & 0 & 0 & 0 & 0 & 0 & 0 & 0 & 0 \\
4139 & Interleave & 0 & 0 & 3 & 76 & 41 & 89 & 1 & 0 \\
4139 & Add & 0 & 0 & 0 & 0 & 0 & 21 & 0 & 0 \\
4139 & Abs. diff. & 0 & 0 & 0 & 0 & 0 & 0 & 26 & 0 \\
\addlinespace[2pt]
5317 & Reverse & 0 & 88 & 15 & 186 & 64 & 0 & 12 & 4 \\
5317 & Interleave & 0 & 142 & 225 & 108 & 0 & 0 & 0 & 68 \\
5317 & Add & 0 & 18 & 79 & 79 & 0 & 44 & 0 & 33 \\
5317 & Abs. diff. & 0 & 0 & 33 & 0 & 0 & 0 & 0 & 0 \\
\addlinespace[2pt]
5393 & Reverse & 0 & 0 & 0 & 0 & 25 & 30 & 1 & 10 \\
5393 & Interleave & 49 & 1 & 0 & 0 & 0 & 246 & 0 & 0 \\
5393 & Add & 0 & 0 & 0 & 60 & 0 & 0 & 26 & 22 \\
5393 & Abs. diff. & 0 & 0 & 167 & 82 & 136 & 155 & 196 & 0 \\
\bottomrule
\end{tabular*}
\label{tab:37}\end{table}

\subsection{Choosing states automatically}
We run the original and three-partner readers on the same prompt. A selector takes the trained state at each selected position and the original state elsewhere. Only prompt positions are eligible. The first four alternatives in Table~\ref{tab:12} choose four positions by random sampling, maximum next-token probability under the reader's final normalization and head, cosine distance from the original state, or cosine distance multiplied by agreement. Agreement is the cosine similarity of the one- and three-partner changes from the original state. It requires a third reader pass. We also rank relative change by the norm of the change divided by the original norm, and distance from prose by mean squared standardized deviations of unit-normalized states from the original prose distribution.

The threshold rule selects all positions whose cosine distance exceeds a cutoff. We tested 0.05, 0.15, 0.30 and 0.50. The development assignment selected 0.15. The token-identity rule was explored after examining development results. For each token ID we average the frozen reader's midpoint states across its occurrences in the calibration prompts. We assign each state to the nearest centroid by cosine similarity. We take the trained state if the original and trained states have different nearest token IDs. This rule uses neither the number nor the positions of the operands. A stricter variant also requires the original nearest ID to agree with the input. A further variant fits separate centroids at each position, making it sensitive to the calibration layout.

\begin{table}[H]
\centering
\caption{Selection controls. Each entry counts exact answers out of 256. Rel. ranks relative change. Agree uses both trained readers. Prose ranks distance from the prose distribution. Full transfers the entire trained sequence.}
\footnotesize\setlength{\tabcolsep}{3pt}\renewcommand{\arraystretch}{1.04}
\begin{tabular*}{\linewidth}{@{\extracolsep{\fill}}lrrrrrrrr@{}}
\toprule
Seed & Omitted & Random & Conf. & Change & Rel. & Agree & Prose & Full \\
\midrule
4139 & Reverse & 0 & 0 & 0 & 0 & 0 & 0 & 0 \\
4139 & Interleave & 0 & 0 & 14 & 12 & 1 & 0 & 3 \\
4139 & Add & 2 & 3 & 50 & 35 & 4 & 0 & 0 \\
4139 & Abs. diff. & 12 & 15 & 64 & 66 & 41 & 8 & 0 \\
\addlinespace[2pt]
5317 & Reverse & 1 & 1 & 19 & 19 & 28 & 0 & 15 \\
5317 & Interleave & 3 & 1 & 80 & 69 & 138 & 1 & 225 \\
5317 & Add & 5 & 12 & 65 & 99 & 159 & 4 & 79 \\
5317 & Abs. diff. & 9 & 4 & 22 & 17 & 78 & 8 & 33 \\
\addlinespace[2pt]
5393 & Reverse & 0 & 0 & 1 & 0 & 2 & 0 & 0 \\
5393 & Interleave & 1 & 0 & 6 & 3 & 10 & 5 & 0 \\
5393 & Add & 2 & 0 & 2 & 2 & 0 & 0 & 0 \\
5393 & Abs. diff. & 6 & 10 & 21 & 39 & 4 & 10 & 167 \\
\bottomrule
\end{tabular*}
\label{tab:38}\end{table}

\begin{table}[H]
\centering
\caption{Exact answers out of 256 for each cosine cutoff and each token-identity variant. ID pools positions. Strict checks the input ID. Pos. conditions on position. Digits uses known operand positions in the pooled identity runs.}
\footnotesize\setlength{\tabcolsep}{3pt}\renewcommand{\arraystretch}{1.04}
\begin{tabular*}{\linewidth}{@{\extracolsep{\fill}}lrrrrrrrrr@{}}
\toprule
Seed & Omitted & 0.05 & 0.15 & 0.30 & 0.50 & ID & Strict & Pos. & Digits \\
\midrule
4139 & Reverse & 0 & 0 & 0 & 0 & 0 & 0 & 0 & 0 \\
4139 & Interleave & 41 & 33 & 34 & 0 & 45 & 45 & 240 & 243 \\
4139 & Add & 0 & 52 & 20 & 3 & 215 & 215 & 218 & 224 \\
4139 & Abs. diff. & 0 & 137 & 36 & 13 & 167 & 167 & 166 & 176 \\
\addlinespace[2pt]
5317 & Reverse & 10 & 31 & 6 & 0 & 27 & 27 & 27 & 29 \\
5317 & Interleave & 190 & 219 & 7 & 0 & 224 & 224 & 210 & 227 \\
5317 & Add & 153 & 215 & 21 & 2 & 214 & 214 & 214 & 239 \\
5317 & Abs. diff. & 16 & 111 & 15 & 6 & 107 & 107 & 97 & 122 \\
\addlinespace[2pt]
5393 & Reverse & 0 & 27 & 2 & 0 & 2 & 2 & 2 & 2 \\
5393 & Interleave & 0 & 0 & 8 & 4 & 0 & 0 & 11 & 11 \\
5393 & Add & 2 & 8 & 0 & 0 & 83 & 83 & 63 & 93 \\
5393 & Abs. diff. & 164 & 153 & 23 & 10 & 130 & 130 & 126 & 149 \\
\bottomrule
\end{tabular*}
\label{tab:39}\end{table}

\FloatBarrier
The token-identity panel refits the same three-partner setup. In that panel the full reader answered 518 of 2,048 questions correctly, the identity rule answered 787 and known digit positions gave 872. In the original selection panel the corresponding full-reader and known-position counts were 519 and 874. We report the assignment-level results because colors and operations reuse inputs and the two fresh assignments provide limited evidence about variation across codes.
\FloatBarrier\subsection{Selective transfer across five families}
Table L1 evaluates the three-partner reader using weighted ridge. For each of three assignments (5711, 5737 and 5779) we trained four readers, each with one operation held out from all three partners. Each reader contributed 256 test questions on the omitted operation. Automatic selection used reference vectors computed on the frozen reader before training. All selective methods require an extra reader pass.
\begin{table}[!htbp]\centering\small\textbf{Table L1.} Exact accuracy (\%) on 3,072 questions per direction. Other transfers every position except the four operand digits.\par\medskip \small\setlength{\tabcolsep}{3pt}\renewcommand{\arraystretch}{1.07}\begin{adjustbox}{max width=\linewidth}\begin{tabular}{@{}lrrrrr@{}}\toprule
Reader $\to$ Answerer & Untrained & Full & Automatic & Digits & Other \\
\midrule
SmolLM2 $\to$ Qwen2.5 & 1.17 & 44.99 & 58.82 & 62.30 & 1.14 \\
SmolLM2 $\to$ TinyLlama & 1.24 & 34.60 & 47.69 & 48.67 & 0.94 \\
TinyLlama $\to$ SmolLM2 & 1.04 & 10.84 & 25.20 & 39.29 & 0.33 \\
TinyLlama $\to$ Qwen2.5 & 0.88 & 10.06 & 30.76 & 46.19 & 0.36 \\
Qwen2.5 $\to$ TinyLlama & 1.20 & 5.47 & 19.30 & 27.54 & 0.68 \\
SmolLM2 $\to$ OLMo & 1.20 & 15.59 & 30.18 & 29.85 & 1.01 \\
Qwen2.5 $\to$ SmolLM2 & 1.01 & 3.19 & 12.11 & 18.36 & 0.26 \\
Pythia $\to$ TinyLlama & 1.20 & 5.34 & 47.56 & 49.61 & 0.49 \\
SmolLM2 $\to$ Pythia & 1.07 & 17.42 & 25.59 & 26.01 & 0.59 \\
TinyLlama $\to$ Pythia & 1.11 & 4.88 & 16.89 & 20.54 & 0.55 \\
Pythia $\to$ Qwen2.5 & 0.98 & 8.17 & 35.19 & 47.20 & 0.16 \\
Qwen2.5 $\to$ OLMo & 1.33 & 6.22 & 11.39 & 13.93 & 0.42 \\
Pythia $\to$ SmolLM2 & 1.14 & 3.16 & 29.88 & 41.15 & 0.07 \\
TinyLlama $\to$ OLMo & 1.14 & 3.16 & 14.49 & 20.02 & 0.65 \\
Qwen2.5 $\to$ Pythia & 1.01 & 1.46 & 1.95 & 4.33 & 0.16 \\
OLMo $\to$ SmolLM2 & 1.01 & 0.00 & 0.00 & 1.37 & 0.00 \\
OLMo $\to$ TinyLlama & 1.17 & 0.10 & 1.30 & 1.86 & 0.13 \\
Pythia $\to$ OLMo & 1.24 & 5.08 & 17.87 & 18.78 & 0.68 \\
OLMo $\to$ Qwen2.5 & 1.20 & 0.00 & 0.29 & 0.85 & 0.00 \\
OLMo $\to$ Pythia & 1.04 & 0.03 & 0.16 & 0.26 & 0.00 \\
Mean & 1.12 & 8.99 & 21.33 & 25.90 & 0.43 \\
\bottomrule\end{tabular}\end{adjustbox}\end{table}

\FloatBarrier
\subsection{Which models can donate a computation?}
Table L2 breaks down Table~\ref{tab:10} by direction. Each graft answers 3,072 questions across three assignments (4139, 4177 and 4211). Each training partner encounters all four operations. The recipient’s assignment of meanings to symbols is held out. Table L1 instead withholds an entire operation from the donor’s training partners. Its untrained baseline therefore refers to a different evaluation.

For the three-partner reader, “Digits” keeps only its four operand states and “Other” keeps the complementary positions. The original reader supplies the remaining states. Both interventions require two reader passes. The final column uses the three-partner reader with a scaled rotation. The other columns use weighted ridge.

\begin{table}[!htbp]\centering\small\textbf{Table L2.} Exact accuracy (\%) by donor and recipient. One and Three count training partners. The last column changes the map while keeping the trained reader fixed.\par\medskip \small\setlength{\tabcolsep}{3pt}\renewcommand{\arraystretch}{1.07}\begin{adjustbox}{max width=\linewidth}\begin{tabular}{@{}lrrrrrr@{}}\toprule
Reader $\to$ Answerer & Untrained & One & Three & Digits & Other & Rotation \\
\midrule
SmolLM2 $\to$ Qwen2.5 & 1.27 & 8.85 & 76.92 & 78.32 & 1.33 & 42.77 \\
SmolLM2 $\to$ Pythia & 0.75 & 0.65 & 19.56 & 18.72 & 0.78 & 0.23 \\
SmolLM2 $\to$ TinyLlama & 1.27 & 11.75 & 38.44 & 59.70 & 1.17 & 0.26 \\
SmolLM2 $\to$ OLMo & 1.43 & 2.21 & 25.65 & 27.34 & 1.24 & 0.00 \\
Qwen2.5 $\to$ SmolLM2 & 1.30 & 0.10 & 0.07 & 9.99 & 0.00 & 0.00 \\
Qwen2.5 $\to$ Pythia & 0.81 & 0.49 & 0.88 & 2.08 & 0.20 & 0.00 \\
Qwen2.5 $\to$ TinyLlama & 1.33 & 0.23 & 1.30 & 22.27 & 0.20 & 0.00 \\
Qwen2.5 $\to$ OLMo & 1.63 & 0.42 & 0.39 & 5.24 & 0.62 & 0.16 \\
Pythia $\to$ SmolLM2 & 1.27 & 0.59 & 9.96 & 34.57 & 0.42 & 0.00 \\
Pythia $\to$ Qwen2.5 & 1.20 & 0.68 & 7.49 & 47.36 & 0.07 & 0.00 \\
Pythia $\to$ TinyLlama & 1.33 & 5.53 & 15.53 & 35.97 & 0.85 & 0.00 \\
Pythia $\to$ OLMo & 1.60 & 0.62 & 14.32 & 12.63 & 0.78 & 0.49 \\
TinyLlama $\to$ SmolLM2 & 1.27 & 8.72 & 31.12 & 33.79 & 1.27 & 0.00 \\
TinyLlama $\to$ Qwen2.5 & 1.14 & 0.23 & 9.38 & 39.78 & 0.29 & 0.00 \\
TinyLlama $\to$ Pythia & 0.75 & 0.39 & 2.60 & 10.35 & 0.98 & 1.66 \\
TinyLlama $\to$ OLMo & 1.46 & 1.40 & 2.67 & 7.23 & 0.91 & 1.60 \\
OLMo $\to$ SmolLM2 & 1.33 & 0.00 & 0.00 & 2.18 & 0.00 & 0.00 \\
OLMo $\to$ Qwen2.5 & 1.20 & 0.00 & 0.00 & 1.50 & 0.00 & 0.00 \\
OLMo $\to$ Pythia & 0.68 & 0.00 & 0.23 & 0.55 & 0.33 & 0.00 \\
OLMo $\to$ TinyLlama & 1.20 & 0.00 & 0.00 & 9.28 & 0.00 & 0.00 \\
Mean & 1.21 & 2.14 & 12.83 & 22.94 & 0.57 & 2.36 \\
\bottomrule\end{tabular}\end{adjustbox}\end{table}

\textbf{Separating task learning from transfer.} We also tested each donor with the three upper halves that supervised it. Each used its own symbol meanings on held-out inputs. This measures how well the trained components work together before changing partners. Since the assignments differ, the score serves as a reference and carries no guarantee of an upper bound.
\begin{table}[!htbp]\centering\small\textbf{Table L3.} Exact accuracy (\%) with the donor’s own training partners and with four other model families as recipients. The last three columns use weighted ridge.\par\medskip
\small\setlength{\tabcolsep}{5pt}\renewcommand{\arraystretch}{1.07}\begin{tabular*}{\linewidth}{@{\extracolsep{\fill}}lrrrr@{}}\toprule
Donor & \shortstack{Own\\partners} & Untrained & \shortstack{Three\\partners} & \shortstack{State\\matching} \\
\midrule
SmolLM2 & 96.93 & 1.18 & 40.14 & 75.27 \\
Qwen2.5 & 24.53 & 1.27 & 0.66 & 51.41 \\
Pythia & 36.97 & 1.35 & 11.82 & 40.96 \\
TinyLlama & 95.88 & 1.16 & 11.44 & 59.96 \\
OLMo & 55.60 & 1.11 & 0.06 & 19.73 \\
\bottomrule\end{tabular*}\end{table}
\FloatBarrier
\textbf{Direction matters.} Three donors outperformed their respective untrained baselines on average. Qwen2.5 and OLMo performed below their own baselines on average. TinyLlama solved most questions with its own training partners, yet transferred poorly to several recipients. The same checkpoints recur across directions, so the 20 comparisons are dependent.
\clearpage\subsection{Replication and the role of the surrounding prompt}
We repeated the state-matching experiment on assignments 5711, 5737 and 5779. The models and task generator were unchanged. Each condition comprises 61,440 evaluations across 20 directions, with the same operand pairs reused across colors, operations and directions. We resampled the three assignments and then the 128 operand pairs within each sampled assignment, preserving the paired comparisons. The intervals describe uncertainty conditional on these five models and the sampled assignments.

Weighted ridge reached 49.52\% (95\% interval 44.23–53.20\%), compared with 14.02\% for scaled rotation, 21.02\% for weighted rotation and 0.31\% for output-only training with ridge. When we restricted the comparison to 52,976 cases where both donors printed the correct numbers, the state-matched graft solved 25,504 and the output-only graft solved 170.

\textbf{Changing only the four operand states.} We kept the surrounding states from the frozen reader on the coded prompt, mapped through ridge. We then inserted either the frozen reader’s states for ordinary numbers or the trained reader’s states for coded numbers. With a scaled rotation on those four positions, the two scores were 31.22\% and 31.11\%, respectively. With weighted ridge they were 53.09\% and 52.81\%. The difference between the two gains was $-0.17$ percentage points (95\% interval $-0.37$ to $+0.03$). On this test, the additional flexibility benefited ordinary and computed inputs about equally.

\textbf{Changing the training partners’ rules.} In a separate comparison with all four operations available, three partners with the same symbol meanings and distinct minibatch seeds achieved 2.68\% across 20 directions. Changing the meanings across partners with those seeds held fixed raised accuracy to 13.18\%. When all three partners shared a minibatch seed, the corresponding rates were 3.62\% and 15.63\%. These comparisons separate variation in the supervision from variation in the training order.
\end{document}